\documentclass{article}
\ifdefined\pdfminorversion\pdfminorversion=7\relax\fi
\usepackage{microtype,graphicx,subcaption,booktabs,multirow,array}
\usepackage{amsmath,amssymb,mathtools,amsthm}
\usepackage[hyperfootnotes=false]{hyperref}

\usepackage[preprint]{icml2027}
\hypersetup{pdfsubject={Preprint}}

\makeatletter
\renewcommand{\printAffiliationsAndNotice}[1]{%
  \global\icml@noticeprintedtrue
  \begingroup
  \renewcommand{\thefootnote}{\textasteriskcentered}%
  \footnotetext{#1\par\medskip\Notice@String}%
  \endgroup
}
\makeatother

\newtheorem{theorem}{Theorem}[section]
\newtheorem{lemma}[theorem]{Lemma}
\newtheorem{corollary}[theorem]{Corollary}

\newcommand{\papertitle}{Learning Shared Continuous Dynamics from Unpaired Population Snapshots}
\icmltitlerunning{Learning Shared Continuous Dynamics from Unpaired Snapshots}
\DeclareMathOperator{\KL}{KL}
\DeclareMathOperator{\diag}{diag}
\DeclareMathOperator{\tr}{tr}
\newcommand{\E}{\mathbb E}
\newcommand{\R}{\mathbb R}
\newcommand{\lseq}{\mathcal{L}_{\mathrm{seq}}}
\newcommand{\ldyn}{\mathcal{L}_{\mathrm{dyn}}}
\newcommand{\reff}{\mathbb P_{\mathrm{ref}}}

\newcommand{\sset}{\mathcal S}
\newcommand{\deltars}{\tau_s-\tau_r}

\newcommand{\cprob}{\mathbb Q}

\begin{document}
\twocolumn[
\icmltitle{\papertitle}
\icmlsetsymbol{corresp}{\textasteriskcentered}
\begin{icmlauthorlist}
\icmlauthor{Mengxi Gao}{}\qquad
\icmlauthor{Zhengyang Han}{}\qquad
\icmlauthor{Changfeng Sun}{}\qquad
\icmlauthor{Liang Han}{corresp}
\end{icmlauthorlist}
\icmlkeywords{Continuous dynamics, unpaired population snapshots, multi-marginal Schr\"odinger bridge, representation learning, optimal transport}
\vskip 0.3in
]
\printAffiliationsAndNotice{Corresponding author: Liang Han.}

\begin{abstract}
Evolving systems are often observed only as ordered, unpaired groups across stages, without tracking individuals or knowing the spacing between stages. Comparing samples across stages mixes evolution with individual differences, yet the same transition acts repeatedly across groups. We propose Multi-Marginal Latent Dynamics (MM-LD), which learns shared coordinates where nonlinear evolution follows a linear stochastic process shared across stages. Its closed-form transitions score candidate matches, estimate relative intervals from stage order, and predict states at any interval. Each intermediate group guides the coordinates from both sides. We chain soft matches through these groups into a maximum-entropy path distribution and fit one shared drift over short and long spans. Without true pairs, candidate averaging pulls mean predictions inward. Sampling from the learned transitions retains spread around each mean to predict populations, whereas bidirectional fitting limits shrinkage when advancing individuals or linking candidates. Across applications, MM-LD recovers interval ordering and long-range paths from stage order on rotating digits, ages unseen faces without age or identity classifier losses, segments and tracks dense cells in unlabeled videos, and predicts held-out populations on three single-cell benchmarks. Code: \href{https://anonymous.4open.science/r/MM-LD-4F19/}{anonymous.4open.science/r/MM-LD-4F19}.
\end{abstract}

\section{Introduction}\label{sec:intro}

Many evolving systems are observed only as ordered groups without tracking individuals across stages, as in cross-age face collections \citep{orel2020lifespan}, destructive single-cell sequencing \citep{weinreb2018fundamental,schiebinger2019optimal}, and unlabeled microscopy videos of dense cells \citep{cibir2023complexeye}. Often only the stage order is known, not how far apart the stages are or what drives the change. Comparing two samples from different stages cannot separate evolution from differences between individuals. Across consecutive groups, however, individual differences vary across samples while the same transition acts repeatedly. Beyond matching stage distributions \citep{lavenant2024toward}, we use these repeated shifts to learn one continuous process that advances states, links candidates, and predicts populations.

Without paired samples, judging which states correspond across stages depends on how they move, yet learning how they move requires candidate matches. Optimal transport and Schr\"odinger bridges infer matches under a preset cost or reference \citep{leonard2014survey,schiebinger2019optimal,tong2024improving,neklyudov2024wasserstein}, with multi-marginal extensions for smooth priors \citep{hong2025smooth}, unequal intervals \citep{lee2025mmsfm}, and alternating projections \citep{haasler2021multimarginal,gravier2026mmtsbm}. When large shifts or rotations depart from that prior, the inferred matches bias the learned dynamics. Recent methods therefore alternate between inferring matches and updating motion \citep{shen2025sbirr,zhang2025mvou,guan2026appex}. As each update must re-score many pairs, a linear stochastic process suits this loop because it gives closed-form means and covariances at any interval. Two challenges remain: stage changes are rarely linear in raw features, and we must estimate one shared process across short and long spans without averaging away state differences.

\begin{figure}[!h]
\centering
\includegraphics[width=0.88\linewidth]{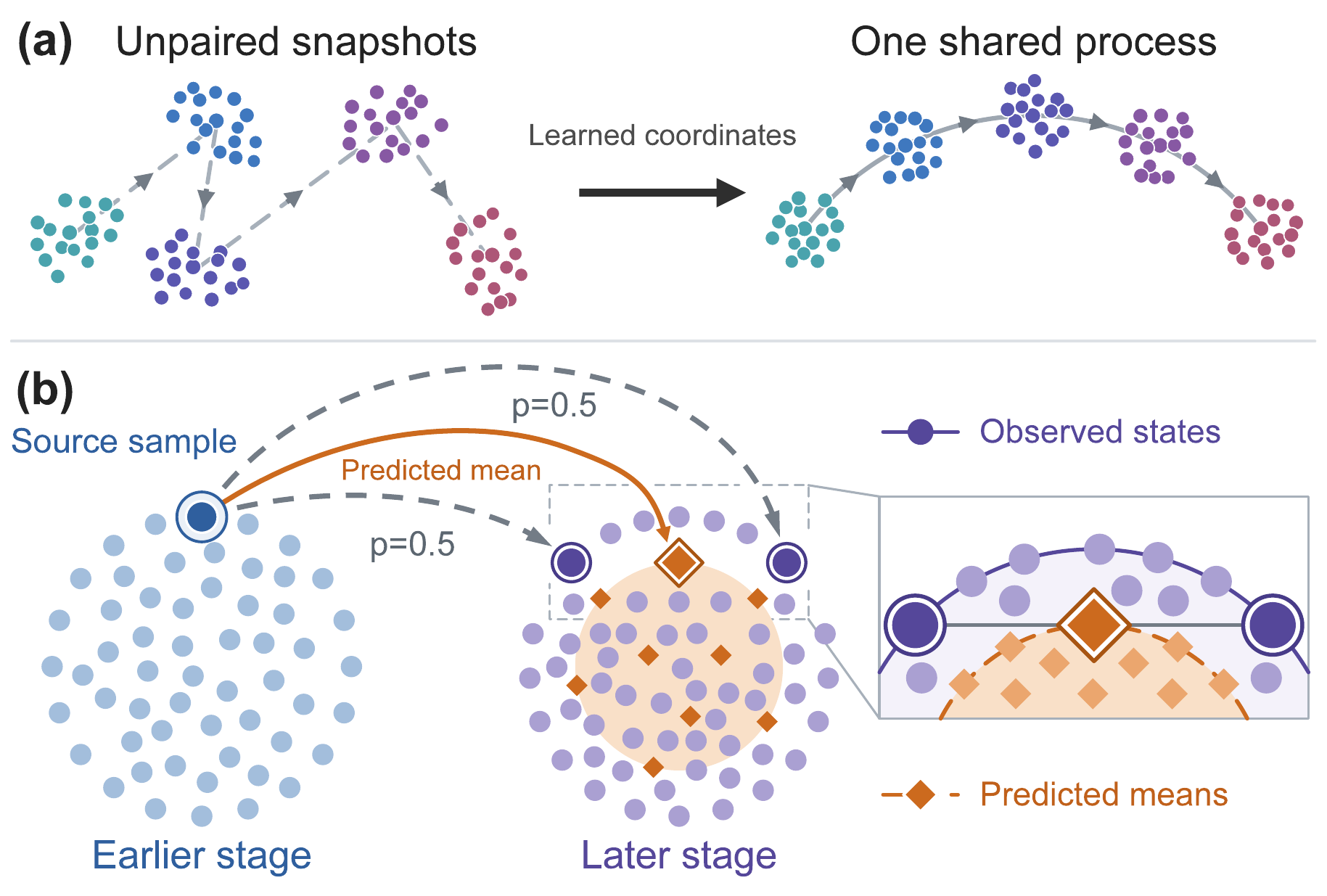}
\caption{\textbf{Shared coordinates and candidate-mean shrinkage.} (a) \textbf{One process across stages.} Stage shifts bend in raw features, whereas shared learned coordinates let one linear process govern all stages. (b) \textbf{One prediction from multiple matches.} Two equally weighted candidates on a curved boundary have their mean inside, pulling regression predictions inward.}
\label{fig:motivation}
\end{figure}

Features that reconstruct observations accurately need not evolve linearly across stages \citep{preechakul2022diffae}. Applying an invertible map after encoding and undoing it before decoding reshapes trajectories without altering reconstruction. Multi-Marginal Latent Dynamics (MM-LD) uses this freedom to model nonlinear evolution with one linear stochastic process in shared learned coordinates (Figure~\ref{fig:motivation}a). Since shrinking all coordinates would also shrink transition errors, we keep pixel reconstruction when learning features \citep{zhang2024scnode} and use volume-preserving layers on precomputed features \citep{dinh2015nice}. Koopman embeddings learn linearizing coordinates from paired trajectories \citep{lusch2018deep,otto2019linearly}. In unpaired groups, each intermediate observation is both a candidate destination from the previous stage and a starting point for the next, so neighboring groups guide its coordinates from both sides. The process that scores these matches and estimates relative intervals from stage order is the same one we use to predict states at any interval.

The same intermediate observations also link distant stages. Chaining adjacent soft matches through intermediate groups gives the unique maximum-entropy distribution among all sequence distributions matching adjacent pairs \citep{haasler2021multimarginal}. Using these long-range matches, we fit one shared drift across short and long spans, penalizing local errors that accumulate across steps.

Even with long-range constraints, one observation may match several plausible successors. Fitting a single prediction to multiple candidates targets their weighted average, pulling predicted means inward even when soft matches cover the target group (Figure~\ref{fig:motivation}b). For fixed matches on one span, the optimal affine Gaussian fit assigns the covariance lost by mean shrinkage to conditional noise, so transition sampling retains spread for population prediction. Advancing an individual along the transition mean discards this noise, and in tracking, mean contraction shifts how the transition density scores observed candidates. We therefore also fit the inverse mean map from observed destinations \citep{azencot2019consistent}, since a map that contracts forward expands when inverted and pushes mapped-back destinations outside the earlier group. In the same single-span setting, we prove that bidirectional fitting minimizes target-weighted forward error among moment-matching affine maps \citep{freirich2021theory}, and under a shared drift we bound scale distortion across spans by the excess bidirectional loss.

On rotating MNIST \citep{lecun1998gradient}, MM-LD recovers the ordering of hidden intervals from stage order alone, and learning coordinates roughly halves $80^\circ$ pixel MSE over a frozen encoder. Across four stages, fitting one shared drift over all spans gives the lowest first-step pixel MSE in each of five runs, with retrieval above $98\%$ throughout. Learned coordinates also widen age progression on unseen faces. In unlabeled microscopy videos, coupling pixel assignment with motion separates touching cells, and bidirectional fitting cuts linking errors in both test wells. On held-out cell populations, the benefit of sampling around predicted centers depends on how widely the fitted drift already spreads them. Across applications, learning one continuous process across stages from unpaired groups supports individual advancement, tracking, and population prediction.

\section{Problem Formulation and Related Work}\label{sec:setup}

\subsection{Problem Formulation}\label{sec:formulation}

We observe $K$ ordered populations across stages without cross-stage pairings, with $n_k$ samples $\mathcal X_k=\{x_{k,1},\ldots,x_{k,n_k}\}$ at stage $k\in\{0,\ldots,K-1\}$. Let $\tau_k$ mark stage $k$ on a relative progression scale rather than clock time, with intervals $h_k=\tau_{k+1}-\tau_k>0$ estimated from stage order when spacing is unknown.

From these groups alone, we seek one shared transition density $p_h(z'\mid z)$ in latent space for any interval $h>0$. For starting states $z_i$ with weights $w_i$ summing to one, mixing gives the predicted population
\[
 \widehat\mu_h=\sum_i w_i\,p_h(\cdot\mid z_i).
\]
We follow the transition mean to advance an individual state, evaluate $p_h$ to score candidate successors in tracking, and sample from $\widehat\mu_h$ to predict an unmeasured population.

Training data provide only stage marginals $\mu_k$ at $\tau_k$ rather than outgoing transitions from each starting state. Relative to a reference process path law $\reff$, the multi-marginal Schr\"odinger bridge selects the closest path law matching all observed marginals \citep{leonard2014survey,haasler2021multimarginal},
\begin{equation}\label{eq:mmsb}
 \mathbb P^\star\in
 \underset{\mathbb P:\,\mathbb P_{\tau_k}=\mu_k,\ \forall k}{\arg\min}
 \KL(\mathbb P\,\Vert\,\reff),
\end{equation}
where $\mathbb P_{\tau_k}$ is the marginal at $\tau_k$. For a Markov reference, Eq.~\eqref{eq:mmsb} decomposes into consecutive bridges \citep{shen2025sbirr} supplying soft correspondences. We learn both the reference process and the coordinates in which it acts.

\subsection{Related Work}\label{sec:related}

Trajectory inference methods differ in how they specify stage intervals and use the fitted process. MMSFM builds paths across groups at given irregular times \citep{lee2025mmsfm}, whereas mvOU-OTFM uses bridges of a fitted linear reference to supervise separate flow and score networks \citep{zhang2025mvou}. MM-LD estimates relative intervals from stage order alone and uses the fitted closed-form transitions directly for matching and prediction.

Coordinate learning without pairings also requires cross-stage supervision. Neural ODE methods supervise representations via stage marginals \citep{huguet2022manifold,zhang2024scnode}, and KoopCell pairs linear latent dynamics with a time-conditioned encoder \citep{lu2026koopcell}. MM-LD encodes observations without stage indices, guiding shared coordinates from neighboring groups via soft matches. Consistent Koopman fitting in both directions \citep{azencot2019consistent} and debiased entropic transport maps \citep{pooladian2022debiaser} act on one step or paired trajectories, whereas MM-LD fits one continuous generator to uncertain matches across unpaired spans (Appendix~\ref{app:related}).

\section{Method}\label{sec:method}

MM-LD alternates between matching adjacent groups in shared coordinates and updating the dynamics. Within each fit, one process scores candidate matches and predicts transitions across all spans. Adjacent matches update the coordinates, relative intervals, and diffusion, while chained matches fit the shared drift under a forward or bidirectional loss chosen for the prediction goal.

\subsection{Coordinates for a Shared Stochastic Process}\label{sec:predict}

We model state evolution with a multivariate Ornstein--Uhlenbeck (mvOU) process acting in shared learned coordinates. An encoder $E_\phi$ maps an observation $x$ to features $u$, and an invertible map $T_\omega$ sends $u$ to a latent state $z\in\R^d$. Both maps are shared across stages and take $x$ without stage index $k$. Write $m_{k,i}$ for $T_\omega(E_\phi(x_{k,i}))$, or its posterior mean when $E_\phi$ is stochastic.

On precomputed features, an unconstrained map could cut transition costs simply by shrinking latent space. We therefore alternate additive coupling layers \citep{dinh2015nice} with orthogonal permutation or mixing matrices $O_\ell$. Partition $u$ into $(u_1,u_2)$. Layer $\ell$ applies a network $g_\ell$ via
\begin{equation}\label{eq:coupling}
\begin{aligned}
 (v_1,v_2)&=\big(u_1,\,u_2+g_\ell(u_1)\big),\\
 (u_1,u_2)&=\big(v_1,\,v_2-g_\ell(v_1)\big).
\end{aligned}
\end{equation}
Subtraction inverts each layer exactly with a triangular unit-determinant Jacobian. Composed with orthogonal matrices $O_\ell$, $T_\omega$ has unit-magnitude Jacobian determinant, reshaping directions while preserving volume without a log-Jacobian term. From raw pixels, we train $E_\phi$ by reconstruction and set $T_\omega$ to identity.

In these coordinates, $Z_t$ follows a shared linear SDE
\begin{equation}\label{eq:sde}
 \mathrm dZ_t=(BZ_t+b)\,\mathrm dt+Q^{1/2}\,\mathrm dW_t,
\end{equation}
with drift $B\in\R^{d\times d}$, $b\in\R^d$, diffusion covariance rate $Q\succ 0$ and standard Brownian motion $W_t$. Integrating Eq.~\eqref{eq:sde} over $h>0$ gives closed-form Gaussian transitions
\begin{equation}\label{eq:transition}
\begin{aligned}
 p_h(z'\mid z)&=\mathcal N\!\big(z'\mid\Phi_h(z),\,C_h\big),\\
 \Phi_h(z)&=A_hz+a_h,\qquad A_h=e^{hB},\\
 a_h&=\!\int_0^h\! e^{vB}b\,\mathrm dv,\quad
 C_h=\!\int_0^h\! e^{vB}Qe^{vB^\top}\mathrm dv,
\end{aligned}
\end{equation}
computed via block matrix exponentials \citep{vanloan1978computing}.

In feature space, advancing $u$ over interval $h$ via $T_\omega^{-1}(\Phi_h(T_\omega(u)))$ reduces to the identity at $h=0$ for any $T_\omega$, while producing nonlinear feature trajectories for $h>0$.

\subsection{Learning Coordinates and Intervals from Unpaired Populations}\label{sec:pair}

At stage $k$, samples carry positive weights $\alpha^k$ summing to one. With true stage-$(k+1)$ successors unknown, a soft coupling $\Pi^k\in\R_+^{n_k\times n_{k+1}}$ distributes source weights across candidates, with row sums $\alpha^k$ and column sums $\alpha^{k+1}$.

Row-normalizing $\Pi^k$ gives transition probabilities $P^k_{ij}$ and a Markov path law over sample indices from $i_0\sim\alpha^0$,
\[
 P_I(i_0,\ldots,i_{K-1})=\alpha^0_{i_0}\prod_{k=0}^{K-2} P^k_{i_k i_{k+1}},\qquad
 P^k_{ij}=\frac{\Pi^k_{ij}}{\alpha^k_i},
\]
with stage marginals $\alpha^0,\ldots,\alpha^{K-1}$. Relative to independent stage draws $\bar\Pi^k$ with entries $\alpha^k_i\alpha^{k+1}_j$, the path relative entropy splits into a sum over consecutive edges. Combining these edge terms with negative log transition densities $\mathcal C^k_{ij}$ under the encoder posteriors gives the sequence objective
\begin{equation}\label{eq:lseq}
 \lseq=\mathcal L_{\rm enc}+\mathcal L_{\rm init}
 +\!\sum_{k=0}^{K-2}\!\big[
 \langle\Pi^k,\mathcal C^k\rangle+
 \KL(\Pi^k\Vert\bar\Pi^k)\big].
\end{equation}
Here $\mathcal L_{\rm enc}$ is expected negative log observation likelihood minus encoder entropy, omitted on precomputed features, and $\mathcal L_{\rm init}$ is the stage-$0$ negative log density (Appendix~\ref{app:pathlaw}).

With parameters and marginals fixed, single-index terms in $\mathcal C^k_{ij}$ are constant over plans, so only the Mahalanobis residual under $C_{h_k}$ enters matching,
\begin{equation}\label{eq:match}
\begin{aligned}
 d^k_{ij}&=\tfrac12\|m_{k+1,j}-\Phi_{h_k}(m_{k,i})\|^2_{C_{h_k}^{-1}},\\
 \Pi^k&=\operatorname{Sinkhorn}_{\alpha^k,\alpha^{k+1}}\!\big(\exp[-d^k]\big),
\end{aligned}
\end{equation}
where $\|e\|_H^2=e^\top H e$, solved over full groups by Sinkhorn scaling \citep{cuturi2013sinkhorn}.

Holding $\{\Pi^k\}$ and $(B,b)$ fixed, we minimize $\lseq$ in Eq.~\eqref{eq:lseq} over all remaining parameters $\Theta$, namely coordinates, intervals, diffusion $Q$, initial density, and observation parameters. Sharing $T_\omega\circ E_\phi$ and the process places each intermediate sample $x_{k,i}$ ($1\le k\le K-2$) between stage-$(k-1)$ predictions and stage-$(k+1)$ candidates,
\begin{equation}\label{eq:coord}
\begin{aligned}
 \mathcal J_{k,i}
 &=\tfrac12\sum_j \Pi^{k-1}_{ji}\|m_{k,i}-\Phi_{h_{k-1}}(m_{k-1,j})\|^2_{C_{h_{k-1}}^{-1}}\\
 &\quad+\tfrac12\sum_\ell \Pi^k_{i\ell}\|m_{k+1,\ell}-\Phi_{h_k}(m_{k,i})\|^2_{C_{h_k}^{-1}}.
\end{aligned}
\end{equation}
Column $i$ of $\Pi^{k-1}$ and row $i$ of $P^k$ give the incoming mean prediction $a^{\mathrm{in}}_{k,i}$ from stage $k-1$ and the outgoing candidate mean $a^{\mathrm{out}}_{k,i}$ in stage $k+1$,
\[
 a^{\mathrm{in}}_{k,i}=\!\sum_j\!\frac{\Pi^{k-1}_{ji}}{\alpha^k_i}\Phi_{h_{k-1}}(m_{k-1,j}),\ 
 a^{\mathrm{out}}_{k,i}=\!\sum_\ell\! P^k_{i\ell}m_{k+1,\ell}.
\]
With residuals $r^{\mathrm{in}}_{k,i}=m_{k,i}-a^{\mathrm{in}}_{k,i}$ and $r^{\mathrm{out}}_{k,i}=a^{\mathrm{out}}_{k,i}-\Phi_{h_k}(m_{k,i})$, differentiating $\mathcal J_{k,i}$ gives (Appendix~\ref{app:coordgrad})
\begin{equation}\label{eq:coordgrad}
 \frac{1}{\alpha^k_i}\nabla_{m_{k,i}}\mathcal J_{k,i}
 =C_{h_{k-1}}^{-1}r^{\mathrm{in}}_{k,i}-A_{h_k}^\top C_{h_k}^{-1}r^{\mathrm{out}}_{k,i}.
\end{equation}
Gradient descent pulls $m_{k,i}$ toward incoming predictions while $A_{h_k}^\top$ transports outgoing residuals from stage $k+1$ back to the same state, updating $T_\omega\circ E_\phi$ from both sides.

When only stage order is known, the same weighted transitions estimate relative intervals. Because scaling all $h_k$ by $c>0$ and $B,b,Q$ by $1/c$ leaves Eq.~\eqref{eq:transition} unchanged, we normalize positive interval weights $\tilde h_k>0$ to sum to one,
\[
 h_k=\frac{\tilde h_k}{\sum_{r=0}^{K-2}\tilde h_r},\qquad
 \tau_0=0,\qquad \tau_{k+1}=\sum_{r=0}^k h_r.
\]
This normalization fixes only the overall progression unit, as different dynamics can explain the same marginals with different relative intervals. Under a given process, $\mathcal C^k_{ij}$ in Eq.~\eqref{eq:lseq} adds $\tfrac12\log\det(2\pi C_{h_k})$ and encoder variance traces to $d^k_{ij}$. That log-determinant is constant across pairs in matching, whereas in interval updates an $h_k$ too small for the shift inflates $d^k_{ij}$ via $C_{h_k}^{-1}$ and an overly large $h_k$ increases $\log\det C_{h_k}$ (Appendix~\ref{app:coordgrad}).

\subsection{Estimating a Shared Drift across Spans}\label{sec:fit}

Adjacent matches leave multiple ways to connect samples across stages into complete paths.

\begin{lemma}[Maximum-entropy path completion]\label{lem:maxent}
The Markov law $P_I$ uniquely maximizes Shannon entropy among index laws matching $\{\Pi^k\}$. When each $\Pi^k$ solves Eq.~\eqref{eq:match}, $P_I$ also uniquely maximizes entropy among laws with stage marginals $\{\alpha^k\}$ whose expected adjacent cost $\sum_k d^k_{i_k i_{k+1}}$ does not exceed that under $\{\Pi^k\}$.
\end{lemma}

Chaining adjacent matches through $P_I$ thus links non-adjacent groups without adding cross-stage dependencies beyond $\{\Pi^k\}$ \citep{haasler2021multimarginal}. Summing over intermediate samples $j$ and extending along the chain gives, for $0\le r<s\le K-1$,
\begin{equation}\label{eq:compose}
\begin{aligned}
 \Pi^{02}_{i\ell}&=\sum_{j}\Pi^0_{ij}\,\frac{\Pi^1_{j\ell}}{\alpha_j^1},\\
 \Pi^{rs}&=\diag(\alpha^r)P^r\cdots P^{s-1}.
\end{aligned}
\end{equation}
Over interval $h_{rs}=\tau_s-\tau_r$, applying $\Phi_{h_{rs}}$ once agrees with composing intermediate mean maps by Eq.~\eqref{eq:transition}. Rather than weighting by $C_{h_k}^{-1}$ as in Eq.~\eqref{eq:lseq}, we fit $(B,b)$ over a span set $\sset$ of all $r<s$ or multi-frame windows, weighting each residual by the inverse arrival covariance $V_s^{-1}$ to scale errors by the spread of the destination group (Appendix~\ref{app:spanreg}).

Although $\Pi^{02}$ is built from $\Pi^0$ and $\Pi^1$, fitting the two-stage span adds a constraint that single-step losses miss. Let $e^0_{ij}=m_{1,j}-\Phi_{h_0}(m_{0,i})$ and $e^1_{j\ell}=m_{2,\ell}-\Phi_{h_1}(m_{1,j})$. Because $\Phi_{h_{02}}=\Phi_{h_1}\circ\Phi_{h_0}$, any intermediate state $m_{1,j}$ splits $m_{2,\ell}-\Phi_{h_{02}}(m_{0,i})$ into $A_{h_1}e^0_{ij}+e^1_{j\ell}$. Conditional independence of $i$ and $\ell$ given $j$ under $P_I$ gives (Appendix~\ref{app:spanreg})
\begin{equation}\label{eq:spandecomp}
\begin{aligned}
 &\E_{\Pi^{02}}\!\big[\|m_{2,\ell}-\Phi_{h_{02}}(m_{0,i})\|^2_{V_2^{-1}}\big]\\
 &\quad=\E_{\Pi^0}\!\big[\|A_{h_1}e^0_{ij}\|^2_{V_2^{-1}}\big]
   +\E_{\Pi^1}\!\big[\|e^1_{j\ell}\|^2_{V_2^{-1}}\big]\\
 &\qquad+2\sum_j\alpha^1_j\big(A_{h_1}r^{\mathrm{in}}_{1,j}\big)^\top V_2^{-1}r^{\mathrm{out}}_{1,j}.
\end{aligned}
\end{equation}
Summing single-step losses omits this cross term, which penalizes local drift errors that point the same way across consecutive steps.

Even when $\Pi^{rs}$ matches the target marginal $\alpha^s$, soft correspondences spread each source's weight across multiple candidates. On span $(r,s)$, each source $m_{r,i}$ induces conditional weights $P^{rs}_{ij}$ and candidate mean $\bar m_i$,
\[
 P^{rs}_{ij}=\frac{\Pi^{rs}_{ij}}{\alpha^r_i},\qquad
 \bar m_i=\sum_j P^{rs}_{ij}m_{s,j}.
\]
With $\hat m_i$ denoting $\Phi_{h_{rs}}(m_{r,i})$, the row-weighted squared error separates into two parts,
\begin{equation}\label{eq:rowdecomp}
\begin{aligned}
 &\sum_j P^{rs}_{ij}\|m_{s,j}-\hat m_i\|^2_{V_s^{-1}}\\
 &\quad=\|\hat m_i-\bar m_i\|^2_{V_s^{-1}}
 +\!\sum_j P^{rs}_{ij}\|m_{s,j}-\bar m_i\|^2_{V_s^{-1}}.
\end{aligned}
\end{equation}
Because states, intervals, and couplings stay fixed in a drift update, the second term does not depend on $B,b$. Minimizing forward squared error therefore fits $\Phi_{h_{rs}}(m_{r,i})$ to $\bar m_i$, contracting predicted centers as in mean projections of entropic transport plans \citep{pooladian2022debiaser} and compounding shrinkage across stages.

Columns of $\Pi^{rs}$ likewise show which stage-$r$ sources can reach each destination $m_{s,j}$. Because $\Phi_{h_{rs}}$ has exact inverse $\Phi_{-h_{rs}}$, each pair $(i,j)\sim\Pi^{rs}$ defines both a forward error from $m_{r,i}$ and a reverse error from the \emph{observed} destination $m_{s,j}$ \citep{azencot2019consistent},
\begin{equation}\label{eq:dyn}
\begin{aligned}
 \ell^{\mathrm{fwd}}_{rs}&=\E_{\Pi^{rs}}\!\big[\|m_{s,j}-\Phi_{h_{rs}}(m_{r,i})\|^2_{V_s^{-1}}\big],\\
 \ell^{\mathrm{rev}}_{rs}&=\E_{\Pi^{rs}}\!\big[\|m_{r,i}-\Phi_{-h_{rs}}(m_{s,j})\|^2_{V_r^{-1}}\big].
\end{aligned}
\end{equation}
Forward fitting averages $\ell^{\mathrm{fwd}}_{rs}$ over $\sset$ to form $\ldyn$, whereas bidirectional fitting averages $\ell^{\mathrm{fwd}}_{rs}$ and $\ell^{\mathrm{rev}}_{rs}$ per span. Algorithm~\ref{alg:main} evaluates $\ldyn$ via cached moments or sampled paths without dense $\Pi^{rs}$ (Appendix~\ref{app:spanreg}).

\begin{algorithm}[t]
\caption{MM-LD Training}\label{alg:main}
\begin{algorithmic}
\STATE \textbf{Input:} $\{\mathcal X_k,\alpha^k\}_{k=0}^{K-1}$, $\sset$, forward or bidirectional fit
\STATE Initialize drift $(B,b)$ and remaining parameters $\Theta$
\FOR{each training step}
  \STATE Compute states $m_{k,i}$ and $h_k\leftarrow \tilde h_k\big/\!\sum_{r=0}^{K-2}\tilde h_r$
  \IF{first step or match refresh is due}
    \STATE $d^k_{ij}\leftarrow \tfrac12\|m_{k+1,j}-\Phi_{h_k}(m_{k,i})\|^2_{C_{h_k}^{-1}}$
    \STATE $\Pi^k\leftarrow \operatorname{Sinkhorn}_{\alpha^k,\alpha^{k+1}}(\exp[-d^k])$
    \STATE $P^k_{ij}\leftarrow \Pi^k_{ij}/\alpha^k_i$ and cache span moments if needed
  \ENDIF
  \STATE Evaluate $\lseq$ in Eq.~\eqref{eq:lseq} with $\{\Pi^k\}$ and $(B,b)$ fixed
  \STATE \textbf{Update} $\Theta$ (including $\tilde h_k$ and $Q$) using $\nabla_\Theta\lseq$
  \IF{drift update is due}
    \STATE Evaluate $\ell^{\mathrm{fwd}}_{rs}$ in Eq.~\eqref{eq:dyn}, plus $\ell^{\mathrm{rev}}_{rs}$ if bidirectional
    \STATE Average over $(r,s)\in\sset$ to form $\ldyn$
    \STATE \textbf{Update} $(B,b)$ using $\nabla_{B,b}\ldyn$
  \ENDIF
\ENDFOR
\STATE \textbf{Output:} $T_\omega\circ E_\phi$, $\{h_k\}$, $(B,b,Q)$, $\{\Pi^k\}$
\end{algorithmic}
\end{algorithm}

\subsection{From Stochastic Transitions to Deterministic Advancement}\label{sec:analysis}

Retaining only the transition mean discards conditional noise around each mean. To compare spread across scales, fix span $(r,s)$ with coupling $\Pi^{rs}$ and covariances $V_r,V_s\succ 0$. Centering each group and multiplying by $V_r^{-1/2}$ and $V_s^{-1/2}$ gives whitened states $X,Y\in\R^d$ of zero mean, covariance $I_d$, and cross-covariance $R=\E_{\Pi^{rs}}[YX^\top]$. Writing whitened $\Phi_{h_{rs}}$ as $MX+c$ with $M=V_s^{-1/2}A_{h_{rs}}V_r^{1/2}$, orthogonality of $Y-RX$ to $X$ gives
\begin{equation}\label{eq:fwdproj}
 \ell^{\mathrm{fwd}}_{rs}(M,c)=\ell^{\mathrm{fwd}}_{rs}(R,0)+\|M-R\|_F^2+\|c\|^2.
\end{equation}
Forward multi-span regression thus fits one shared generator toward each span's predictor $R$ in whitened space.

\begin{theorem}[Gaussian transitions and moment-preserving advancement]\label{thm:opt}
Let $X,Y\in\R^d$ be the whitened states under $\Pi^{rs}$ and $U\diag(\rho_1,\ldots,\rho_d)W^\top$ a singular value decomposition of $R$, where $0\le\rho_i\le 1$ measures directional linear correlation under the coupling.
\begin{enumerate}
\item[(i)] When $I_d-RR^\top$ is positive definite, minimizing $\E_{\Pi^{rs}}[-\log\mathcal N(Y\mid MX+c,D)]$ over $M,c$ and $D\succ 0$ uniquely yields $(R,0)$ and noise covariance $D=I_d-RR^\top$. Sampling $RX+\eta$ with independent $\eta\sim\mathcal N(0,I_d-RR^\top)$ preserves covariance $I_d$, whereas centers $RX$ have covariance $RR^\top\preceq I_d$.
\item[(ii)] Among affine maps $\widehat Y=MX+c$ matching $Y$ in zero mean and covariance $I_d$, minimizing $\E_{\Pi^{rs}}[\|Y-\widehat Y\|^2]$ has the same minimizers as minimizing the bidirectional sum $J(M,c)$,
\[
 \E_{\Pi^{rs}}\!\big[\|Y-MX-c\|^2+\|X-M^{-1}(Y-c)\|^2\big],
\]
over invertible $M$ and $c$, attained at $(UW^\top,0)$, unique if $\det R\ne 0$, with excess forward risk $\sum_i(1-\rho_i)^2$.
\end{enumerate}
\end{theorem}

\begin{corollary}[Scale control under a shared drift]\label{cor:shared}
Under a shared generator $B,b$, let $M_{rs}$ have singular values $s_{rs,1},\ldots,s_{rs,d}$ on span $(r,s)$ and let $\varepsilon_{rs}$ denote the excess bidirectional sum $J(M_{rs},c_{rs})-J_{rs}^\star$ over the single-span minimum $J_{rs}^\star$ of Theorem~\ref{thm:opt}(ii). Then for $1\le i\le d$,
\[
 \sum_{\ell}(\log s_{rs,\ell})^2\le \tfrac12\varepsilon_{rs},\quad
 e^{-\sqrt{\varepsilon_{rs}/2}}\le s_{rs,i}\le e^{\sqrt{\varepsilon_{rs}/2}}.
\]
\end{corollary}

In original coordinates, Theorem~\ref{thm:opt}(ii) gives $V_s^{1/2}UW^\top V_r^{-1/2}$, mapping $V_r$ to $V_s$ \citep{freirich2021theory,pooladian2022debiaser}, whereas sampling Eq.~\eqref{eq:transition} yields covariance $A_hV_rA_h^\top+C_h$ (Appendix~\ref{app:var}). With intrinsic noise, conditional means are less dispersed than the target group, and Theorem~\ref{thm:opt}(ii) quantifies the forward-error cost of matching moments. We thus use forward fitting with transition sampling for population prediction, and bidirectional fitting when maintaining separation between predicted centers matters for advancement or association (Table~\ref{tab:impl}).

\section{Experiments}\label{sec:exp}

\begin{figure*}[t]
\centering
\includegraphics[width=0.90\linewidth]{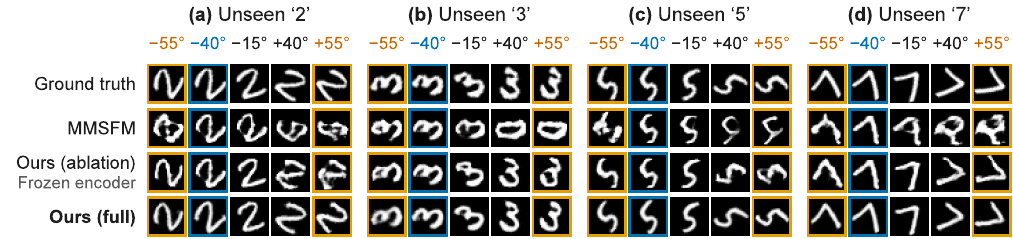}
\caption{\textbf{Rotations of four held-out MNIST images.} Each group shows the source angle $-40^\circ$ (blue), interpolation at $-15^\circ$, prediction at $+40^\circ$ and extrapolation to $\pm55^\circ$ (orange). Our ablation freezes the encoder. The full model learns it jointly with the dynamics.}
\label{fig:examples}
\end{figure*}

Controlled rotating MNIST first verifies interval and trajectory recovery against exact paths. Facial aging extends individual advancement to high-dimensional semantic changes without a known formula. Unlabeled microscopy videos provide unsegmented frames, coupling sample extraction with trajectory inference. Finally, held-out single-cell populations evolve with intrinsic noise, testing population prediction under forward and bidirectional fits.

\subsection{Rotating MNIST}\label{sec:digits}

We train on five disjoint 5,000-digit MNIST groups \citep{lecun1998gradient} at $-40^\circ$, $-30^\circ$, $0^\circ$, $25^\circ$, and $40^\circ$ given only stage order, rotating held-out digits for exact targets. We report pixel MSE and Top-1 retrieval among 2,560 candidates in a frozen encoder (Appendix~\ref{app:digitimpl}).

\begin{table}[!b]
\caption{\textbf{Intervals and coordinates under unequal rotations.} Two-way $80^\circ$ and $\pm55^\circ$ extrapolation (three runs, static OT deterministic). Static OT, OT-CFM, and MMSFM use frozen 32-D codes.}
\label{tab:digits}
\centering\small\setlength{\tabcolsep}{2pt}
\begin{tabular*}{\columnwidth}{@{\extracolsep{\fill}}lrrr@{}}
\toprule
&\multicolumn{2}{c}{$80^\circ$}&$\pm55^\circ$\\
\cmidrule(lr){2-3}\cmidrule(l){4-4}
Method & Top-1 (\%)$\uparrow$ & MSE$\downarrow$ & MSE$\downarrow$\\
\midrule
Static OT + affine & 0.12 & 0.2092 & 0.1578\\
OT-CFM & 0.08 & 0.1489 & 0.1207\\
MMSFM & 0.11 & 0.1112 & 0.0945\\
scNODE-style ODE & 0.62 & 0.0907 & 0.0889\\
\midrule
Ours (fixed, equal intervals) & 83.50 & 0.0217 & 0.0456\\
Ours (fixed, learned intervals) & 98.20 & 0.0155 & 0.0186\\
Ours (joint) & \textbf{99.79} & \textbf{0.0074} & \textbf{0.0099}\\
\bottomrule
\end{tabular*}
\end{table}

Without angle labels, all 10 forward and bidirectional runs recover the four-interval order within three percentage points of truth (Appendix~\ref{app:digitresults}). Cross-group shifts thus calibrate relative intervals, locating intermediate test angles by linear interpolation between learned stage positions.

In fixed features, learned intervals lift $80^\circ$ retrieval past $98\%$ (Table~\ref{tab:digits}), as lookup succeeds whenever a prediction lies closer to its rotated target than to other digits. Matching the instance, however, does not ensure accurate state evolution. In Figure~\ref{fig:examples}, advancing in frozen features distorts the strokes of digits 2 and 5 over wide rotations and $\pm55^\circ$ extrapolation, whereas joint coordinate learning roughly halves pixel MSE within and beyond the training range (Table~\ref{tab:digitsingle}) since reconstruction preserves appearance while transition losses straighten paths. External baselines \citep{tong2024improving,zhang2024scnode,lee2025mmsfm} fail over wide angles, with MMSFM accurate at $10^\circ$ yet closing digit 3 by $80^\circ$.

\begin{table}[!b]
\caption{\textbf{Multi-span shared drift and inverse constraint.} (a) First-interval Top-1 in both directions (\%, five runs, $45^\circ$ step). (b) Forward Top-1 (\%) from $-40^\circ$ and predicted/target variance ratio (five paired runs).}
\label{tab:direction}
\centering\small\setlength{\tabcolsep}{2pt}
\begin{tabular*}{\columnwidth}{@{\extracolsep{\fill}}lrrrr@{}}
\toprule
&\multicolumn{2}{c}{Adjacent spans}&\multicolumn{2}{c}{All spans}\\
\cmidrule(lr){2-3}\cmidrule(l){4-5}
(a) Four-stage drift fit & Mean & Min. & Mean & Min.\\
\midrule
Separate per interval & 80.94 & 7.19 & 82.27 & 13.32\\
Shared across stages & 89.59 & 51.25 & \textbf{99.55} & \textbf{98.83}\\
\bottomrule
\end{tabular*}
\par\vspace{5pt}
\begin{tabular*}{\columnwidth}{@{\extracolsep{\fill}}lrrrr@{}}
\toprule
&\multicolumn{2}{c}{$10^\circ$ rotation}&\multicolumn{2}{c}{$80^\circ$ rotation}\\
\cmidrule(lr){2-3}\cmidrule(l){4-5}
(b) Five-stage fit & Top-1$\uparrow$ & Ratio & Top-1$\uparrow$ & Ratio\\
\midrule
Forward fit & $99.70\pm0.06$ & 0.810 & $40.23\pm1.33$ & 0.326\\
Bidirectional fit & $99.84\pm0.04$ & 1.002 & $\mathbf{99.77}\pm0.06$ & 1.033\\
\bottomrule
\end{tabular*}
\end{table}

Intermediate groups also resolve paths that endpoints alone leave underdetermined. Taking the principal matrix logarithm of our five-stage $-40^\circ$ to $+40^\circ$ affine map preserves $99.77\%$ endpoint retrieval yet drops $-15^\circ$ retrieval from $99.84\%$ to $13.53\%$ (Table~\ref{tab:p0calib}). Under a shared process, later groups constrain early motion as well. Across four 2,000-digit groups $45^\circ$ apart (Table~\ref{tab:direction}a), longer spans help little under separate drifts ($80.94\%$ to $82.27\%$). Even with a shared drift, fitting only adjacent spans allows locally plausible steps that deviate downstream, leaving one run at $51.25\%$. Adding longer spans penalizes compounding errors via Eq.~\eqref{eq:spandecomp}, lifting all five runs to at least $98.83\%$ with lower first-step pixel MSE.

\begin{figure*}[t]
\centering
\includegraphics[width=0.93\linewidth]{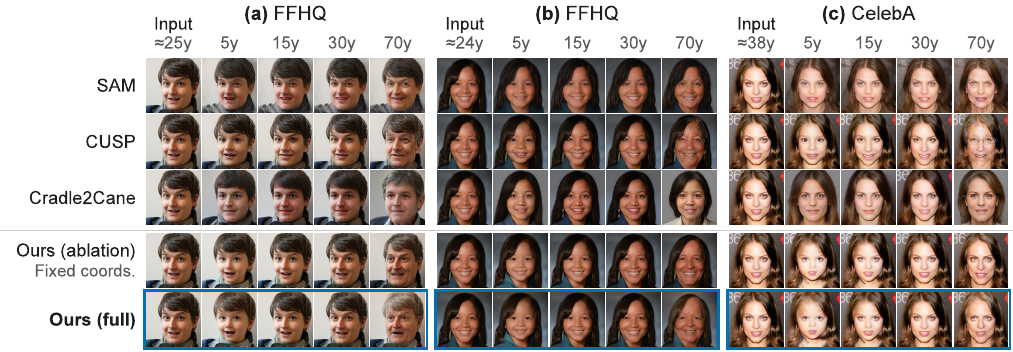}
\caption{\textbf{Target-age editing on three faces.} Input and four of seven target ages on held-out FFHQ faces (a, b) and one CelebA face (c). Our variants apply the mean shift of 128 source-group codes.}
\label{fig:face}
\end{figure*}

High short-range accuracy also hides contraction from candidate averaging (Table~\ref{tab:direction}b). Over $10^\circ$, both fits exceed $99\%$ retrieval because slightly contracted predictions still lie nearest to their targets, though forward centers lose one-fifth of target variance. By $80^\circ$, the forward variance ratio falls to $0.326$ and retrieval to $40.23\%$, as under direct Eq.~\eqref{eq:lseq} drift updates (Appendix~\ref{app:digitresults}), whereas bidirectional fitting keeps the ratio near one with $99.77\%$ retrieval. With features and plans fixed, replacing forward matrix $R$ by $UW^\top$ from Theorem~\ref{thm:opt} lifts $80^\circ$ retrieval from $33.26\%$ to $98.30\%$, and scale distortion dominates the forward fit's excess bidirectional loss at $80^\circ$ (Table~\ref{tab:cordecomp}). Adjacent moment calibration and bidirectional training both reach $99.86\%$ mean interpolation retrieval, while bidirectional training avoids post-hoc calibration and cuts mean forward $80^\circ$ and extrapolation MSE by $18.7\%$ and $7.3\%$, improving all five pairs (Table~\ref{tab:p0calib}).

\subsection{Face Age Progression}\label{sec:face}

\begin{table}[!b]
\caption{\textbf{Face age progression.} Span is mean estimated age difference in years, at shifts $\pm0.75$ for direct progression and ages 5 and 70 for editing. ID@35 gives endpoint similarity at a 35-year mean span. Mean ID averages seven target ages.}
\label{tab:face}
\centering\small\setlength{\tabcolsep}{2pt}
\begin{tabular*}{\columnwidth}{@{\extracolsep{\fill}}lrrrr@{}}
\toprule
&\multicolumn{2}{c}{FFHQ}&\multicolumn{2}{c}{CelebA}\\
\cmidrule(lr){2-3}\cmidrule(l){4-5}
Direct progression & Span & ID@35 & Span & ID@35\\
\midrule
Ours (fixed) & 33.19 & 0.540 & 29.22 & 0.450\\
Supervised direction & 29.94 & 0.644 & 27.75 & 0.532\\
Ours (full) & 41.35 & 0.592 & 39.26 & 0.485\\
\midrule
Target-age editing (mean shift) & Span & Mean ID & Span & Mean ID\\
\midrule
SAM & 41.21 & 0.480 & 39.13 & 0.375\\
CUSP & 45.83 & 0.359 & 40.18 & 0.315\\
Cradle2Cane & 21.19 & 0.427 & 19.05 & 0.361\\
Ours (fixed) & 40.24 & 0.709 & 31.85 & 0.617\\
Ours (full) & 46.52 & 0.705 & 34.49 & 0.614\\
\bottomrule
\end{tabular*}
\end{table}

Across seven unpaired FFHQ-Aging bands of different people \citep{karras2019style,orel2020lifespan}, we fit coupling layers and a bidirectional multi-span drift on frozen 512-D DiffAE codes \citep{preechakul2022diffae} without age or identity classifier losses. We evaluate 48 held-out FFHQ and 300 CelebA faces \citep{liu2015celeba}, decoding with input diffusion residuals (Appendix~\ref{app:faceimpl}). We report age span with ArcFace similarity \citep{deng2019arcface}, as copying inputs gives zero span while unconstrained edits lose identity.

Without source ages or references, shifts of $\pm0.75$ yield face-specific jaw, hair, and skin changes that transfer to CelebA (Figure~\ref{fig:direct}). Learned coordinates widen the mean age span over fixed codes by $8.16$ and $10.04$ years on FFHQ and CelebA and exceed a supervised direction by over $11$ years (Table~\ref{tab:face}). At a matched 35-year span, they raise identity similarity under InsightFace while trailing slightly under DINOv2 (Appendix~\ref{app:faceresults}). The supervised direction keeps higher ArcFace similarity as one global vector mainly alters adult skin texture and saturates below 45 years.

Target-age editing uses the same checkpoint, mapping ages to positions to advance 128 source codes and add their mean shift (Figure~\ref{fig:face}, Appendix~\ref{app:faceimpl}). Both MM-LD variants exceed external editors in mean ArcFace similarity \citep{alaluf2021sam,gomez2022cusp,liu2025cradle2cane} (Table~\ref{tab:face}), while learned coordinates widen FFHQ and CelebA spans over fixed codes by $6.3$ and $2.6$ years and lower target-age error (Table~\ref{tab:facemae}), changing mean identity by under $0.005$ and preserving pose, background, and accessories on CelebA (Figure~\ref{fig:agesceleba}).

\subsection{Cell Segmentation and Tracking}\label{sec:video}

In microscopy, estimated cross-frame correspondences form cell trajectories. Merging touching cells or splitting elongated ones causes position and shape jumps that raise transition costs. On two unlabeled ComplexEye videos \citep{cibir2023complexeye}, we train a pixel assignment head on Cellpose features \citep{stringer2025cellpose3} jointly with a shared drift over cell position and shape, with a boundary state for cells entering or leaving view (Appendix~\ref{app:videoimpl}).

\begin{figure}[!t]
\centering
\includegraphics[width=0.80\linewidth]{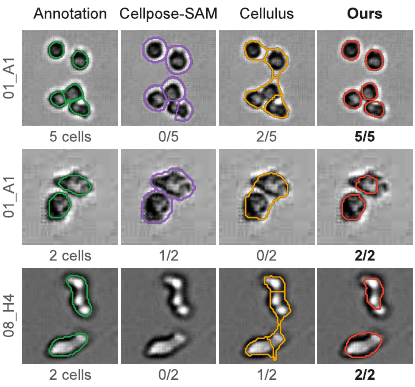}
\caption{\textbf{Segmentation on matched fields} ($0.5$ IoU). Cellulus merges the mid-row pair and splits two bottom cells into four.}
\label{fig:video}
\end{figure}

\begin{table}[!b]
\caption{\textbf{Segmentation and tracking in two wells} (\%). LapTrack links Cellpose detections, and 64\,s recall requires five-frame tracks.}
\label{tab:video}
\centering\small\setlength{\tabcolsep}{2pt}
\begin{tabular*}{\columnwidth}{@{\extracolsep{\fill}}lrrr@{}}
\toprule
Method & Mask F1 & 16\,s link F1 & 64\,s recall\\
\midrule
\multicolumn{4}{@{}l}{\emph{Dense well 01\_A1}}\\
Cellpose 3 & 30.8 & 24.0 & 17.3\\
Cellpose-SAM & 77.5 & 70.4 & 59.1\\
Cellulus + Attrackt & 87.4 & 84.3 & 77.3\\
Ours (forward) & \textbf{93.6} & 89.1 & 83.0\\
Ours (bidirectional) & \textbf{93.6} & \textbf{89.3} & \textbf{83.9}\\
Cellulus + Ours (forward) & 87.4 & 84.7 & 76.8\\
Cellulus + Ours (bidirectional) & 87.4 & 84.6 & 77.0\\
\midrule
\multicolumn{4}{@{}l}{\emph{Drug-treated well 08\_H4}}\\
Cellpose 3 & 18.9 & 9.7 & 3.4\\
Cellpose-SAM & 60.8 & 47.4 & 23.8\\
Cellulus + Attrackt & \textbf{90.0} & 86.5 & 79.2\\
Ours (forward) & 89.0 & 80.8 & 63.3\\
Ours (bidirectional) & 89.0 & 81.6 & 65.0\\
Cellulus + Ours (forward) & \textbf{90.0} & 87.2 & 80.1\\
Cellulus + Ours (bidirectional) & \textbf{90.0} & \textbf{87.7} & \textbf{81.4}\\
\bottomrule
\end{tabular*}
\end{table}

\begin{table}[!t]
\caption{\textbf{Predicting held-out populations.} Mean MMD$^2$ (three runs) from the prior stage (gene space on GSE305370, 50 PCs on EB and CITE-seq).}
\label{tab:sc}
\centering\small\setlength{\tabcolsep}{2pt}
\begin{tabular*}{\columnwidth}{@{\extracolsep{\fill}}lrrr@{}}
\toprule
Method & GSE305370 & EB & CITE-seq\\
\midrule
OT-CFM & \textbf{0.0270} & 0.1922 & 0.1146\\
SF$^2$M & 0.0275 & 0.1935 & 0.1115\\
MIOFlow & 0.0427 & 0.1480 & 0.1241\\
APPEX & 0.0384 & 0.1610 & 0.1382\\
mvOU-OTFM & 0.0279 & 0.1572 & 0.1487\\
MMSFM & 0.0428 & 0.1471 & 0.1249\\
\midrule
Ours (fixed coordinates) & 0.0334 & 0.1273 & 0.1806\\
Ours (learned coordinates) & 0.0286 & \textbf{0.1269} & \textbf{0.1054}\\
\bottomrule
\end{tabular*}
\end{table}

\begin{table}[!t]
\caption{\textbf{Fitting direction and population prediction} (50 PCs, three paired runs). Ratio divides predicted by observed variance.}
\label{tab:scbi}
\centering\small\setlength{\tabcolsep}{1.6pt}
\begin{tabular*}{\columnwidth}{@{\extracolsep{\fill}}lrrrr@{}}
\toprule
&\multicolumn{2}{c}{EB (3 holdouts)}&\multicolumn{2}{c}{CITE-seq}\\
\cmidrule(lr){2-3}\cmidrule(l){4-5}
Fit and prediction & Ratio & MMD$^2\downarrow$ & Ratio & MMD$^2\downarrow$\\
\midrule
Forward, centers & 0.490 & 0.3982 & 0.960 & 0.1397\\
Bidirectional, centers & 0.847 & 0.1940 & 1.391 & 0.1490\\
Forward, samples & 0.850 & \textbf{0.1269} & 1.260 & \textbf{0.1054}\\
Bidirectional, samples & 1.216 & 0.1338 & 1.597 & 0.2065\\
\bottomrule
\end{tabular*}
\end{table}

Table~\ref{tab:video} compares MM-LD with Cellpose plus LapTrack \citep{fukai2023laptrack,pachitariu2025cellposesam} and Cellulus plus Attrackt \citep{wolf2023cellulus,lalit2025attrackt}. On 01\_A1, joint training separates touching cells merged by Cellulus (Figure~\ref{fig:video}), detecting $95.0\%$ vs.\ $51.7\%$ of crowded cells. Perfect linking on Cellulus masks recovers at most $77.4\%$ of five-frame tracks on 01\_A1, whereas our joint fit reaches $83.9\%$. Bidirectional fitting alters mask F1 by under $0.04$ points and lifts five-frame recall by $0.9$ and $1.7$ points on the two wells.

On 08\_H4, joint training refines masks around initial Cellpose centers without adding proposals, detecting 14,104 of 21,382 tracks and capping recall at $66.0\%$ before linking. On fixed Cellulus masks, bidirectional fitting cuts five-frame link failures over forward fitting and calibration on both wells (Table~\ref{tab:trackcounts}), beating Attrackt in recall on 08\_H4 while the 01\_A1 gain comes from separating crowded cells.

\subsection{Predicting Held-Out Cell Populations}\label{sec:sc}

Single-cell sequencing is destructive, so we hold out an interior stage and advance the prior stage to the learned midpoint from stage order (Appendix~\ref{app:scimpl}). We test GSE305370 day 4 in gene space \citep{demeo2025active}, three EB holdouts \citep{moon2019visualizing}, and CITE-seq day 4 in 50 PCs \citep{tong2024improving,ying2026beyond}, alongside mvOU-OTFM \citep{zhang2025mvou} trained on fitted mvOU bridges.

Learned coordinates beat fixed ones on all three sets, cutting MMD$^2$ on GSE305370 and CITE-seq and transport distance on EB (Tables~\ref{tab:sc} and \ref{tab:scbaselines}). MM-LD has the lowest MMD$^2$ on both public 50-PC sets and beats mvOU-OTFM across PC projections, while OT-CFM and SF$^2$M lead on GSE305370 and retained-stage CITE-seq PCA, where MM-LD still beats mvOU-OTFM, APPEX, and MIOFlow (Appendix~\ref{app:scresults}). Stage-order intervals also beat fixed time grids on all three sets by adapting to uneven speeds (Table~\ref{tab:scdays}).

In Table~\ref{tab:scbi}, forward centers lose over half the EB variance. Bidirectional centers match the variance ratio of forward sampling ($0.847$ vs.\ $0.850$) at higher MMD$^2$, as separating deterministic centers lacks local cell-level spread, while sampling from bidirectional fits overshoots variance on both sets. Direct sampling without right-hand test groups matches conditional bridges within $0.004$ mean MMD$^2$ across four settings (Table~\ref{tab:scbridge}), and transition noise likewise aids two-stage GSE305370 propagation from day 2 (Figure~\ref{fig:scday4}) while changing day-3 forward predictions little (Table~\ref{tab:scquery}).

\section{Conclusion and Limitations}\label{sec:end}

MM-LD uses intermediate groups from both sides to learn shared coordinates, estimates intervals from stage order, and chains matches to fit one continuous process across spans. Under uncertain matches, bidirectional fitting limits individual shrinkage, while sampling retains population spread.

Closed-form transitions assume a time-homogeneous linear process in invertible coordinates and mass-preserving plans, giving unimodal Gaussian transitions from each state. Extending MM-LD to single-state branching and unbalanced growth remains open.

\clearpage
\section*{Impact Statement}
Inferring continuous dynamics from unpaired observations can reduce annotation demands in live-cell microscopy and help pinpoint developmental transitions that need denser sampling. At the same time, population-level consistency does not guarantee individual-level fidelity: shifts in sampling protocol or selective cell survival can mimic intracellular progression, so biological hypotheses drawn from predicted trajectories require independent experimental validation. Likewise, cross-sectional face groups can differ in demographic composition and imaging conditions, which a learned model may absorb into apparent aging. All experiments in this work rely exclusively on public benchmarks and public pretrained backbones without collecting new human data. Downstream face editing should require informed consent, carry clear synthetic-media labeling, and never inform forensic, identity, or future-appearance decisions.

\section*{AI Disclosure Statement}
We used OpenAI ChatGPT, Codex, and Google Gemini to assist with mathematical derivations and proof checking, search related literature, develop and debug experimental code, and draft, translate, and assemble portions of the manuscript, figures, and tables. All AI-assisted outputs were independently verified by the authors: we checked every mathematical proof step, tested analytic predictions on controlled synthetic data, located and read all cited references to verify bibliographic accuracy, recomputed paired statistics directly from individual run logs against saved evaluation records, and cross-checked visual panels against raw model outputs. The authors remain fully responsible for the problem formulation, experimental design, interpretation of results, and accuracy of all content in this paper.

\bibliographystyle{icml2027}
\bibliography{references}
\clearpage
\appendix
\onecolumn
\renewcommand{\arraystretch}{1.04}
\numberwithin{table}{section}
\numberwithin{figure}{section}
\numberwithin{equation}{section}

\clearpage
\section{Extended Related Work}\label{app:related}

\subsection{Inferring Correspondences and Learning Dynamics}

Several path laws can agree with the same observed marginals \citep{weinreb2018fundamental,lavenant2024toward,beyondgradient2026}. Optimal transport and action-based formulations infer couplings or velocity fields by minimizing transport costs across snapshots \citep{schiebinger2019optimal,neklyudov2024wasserstein}. The resulting pairs can supervise a continuous flow \citep{lipman2023flow,tong2024improving}. SF$^2$M uses endpoint couplings and conditional bridges to train a diffusion model \citep{tong2024simulation}, while smooth Schr\"odinger bridges encourage higher-order trajectory smoothness via a Gaussian prior \citep{hong2025smooth}. Across multiple populations, MMSFM fits flows at given irregular times \citep{lee2025mmsfm}, and MMtSBM alternates Markovian and reference projections across marginals \citep{gravier2026mmtsbm}.

For a fixed Markov reference, the multi-marginal bridge reduces to a chain of adjacent couplings \citep{haasler2021multimarginal}. Learning a shared reference lets information pass across these coupling problems: SBIRR alternates bridge estimation with reference updates \citep{shen2025sbirr}, APPEX alternates trajectory inference with parameter estimation for additive-noise SDEs \citep{guan2026appex}, and mvOU-OTFM fits a closed-form multivariate Ornstein--Uhlenbeck reference within this loop \citep{zhang2025mvou}.

The role of the fitted process in prediction also varies. In mvOU-OTFM, bridges of the linear reference provide training targets for separate flow and score networks \citep{zhang2025mvou}. In MM-LD, the fitted process itself predicts conditional distributions in learned coordinates while estimating relative intervals from stage order alone. A change in an estimated interval updates both the weights assigned to candidate matches and the distribution predicted from a new state, using one drift generator across adjacent intervals and their multi-step sums.

\subsection{Learning Coordinates for Dynamics}

Work on Koopman representations uses nonlinear observables to express temporal evolution with linear operators \citep{lusch2018deep,otto2019linearly}. With paired observations, linear prediction in the learned space is supervised directly by the observed successor of the same trajectory. For unpaired cells, a representation can instead be trained through population distributions predicted by a continuous neural ODE or flow \citep{huguet2022manifold,zhang2024scnode}. KoopCell \citep{lu2026koopcell} combines a time-conditioned variational encoder with latent linear evolution, using the weak form of the continuity equation to relate changes in population averages of test functions to a generator. Lift--project SDEs \citep{wang2026liftproject} instead augment partially observed low-dimensional states with extra hidden coordinates under a time-homogeneous SDE.

In our formulation, neither the encoder nor the coordinate map adds hidden state dimensions or takes a stage input, so progression intervals enter the dynamics through the closed-form process. Every intermediate observation participates in both neighboring bridge couplings, receiving the two-sided transition gradient in Eq.~\eqref{eq:coordgrad} from incoming predictions and outgoing candidates simultaneously. This mechanism updates either an image encoder trained with observation reconstruction or a volume-preserving invertible map on precomputed features.

\subsection{Candidate Averaging and Inverse Constraints}

Extracting a deterministic map from an entropic optimal transport plan via conditional expectation introduces shrinkage bias, and dual potential centering or debiasing has been studied for single-step transport map estimation \citep{pooladian2022debiaser}. When paired inputs and targets are available, distribution-constrained minimum-MSE estimation characterizes the perception--distortion tradeoff in Wasserstein space \citep{freirich2021theory}, while consistent dynamic mode decomposition fits a linear operator and its inverse to paired trajectories in both temporal directions \citep{azencot2019consistent}.

Here a single continuous generator must fit consistently across short and long spans under unpaired soft correspondences. Rather than altering Sinkhorn potentials or assuming paired samples, we pair forward residuals with reverse residuals evaluated at observed destinations under each endpoint group's covariance in Eq.~\eqref{eq:dyn}. Scaling the two terms by $V_s^{-1}$ and $V_r^{-1}$ expresses each residual relative to the spread of its destination group. Theorem~\ref{thm:opt} shows that this bidirectional objective minimizes forward error among moment-preserving affine maps on a fixed span, while Corollary~\ref{cor:shared} bounds singular-value distortion when all spans share one continuous generator, complemented by cross-stage error consistency in Eq.~\eqref{eq:spandecomp}. Table~\ref{tab:direction}b measures center spread across spans, and Tables~\ref{tab:scbi} and \ref{tab:scquery} compare center progression with transition sampling on held-out populations.

\clearpage
\section{Mathematical Details}\label{app:details}

\subsection{From a Path Law to the Sequence Objective}\label{app:pathlaw}

\paragraph{Markov reference.}
A constraint on an observed population involves the state at the corresponding stage. Conditional on these states, taking the reference bridges between observations minimizes the conditional relative entropy, with value zero. It remains to choose the joint law of the states at the $K$ observation positions. For a Markov reference this law can itself be taken Markov. Indeed, let $P$ be a candidate joint law and $P_{\rm M}$ the Markov law with the same consecutive pairs. Whenever the relative entropies are finite,
\[
 \KL(P\,\Vert\,R)=\KL(P\,\Vert\,P_{\rm M})+\KL(P_{\rm M}\,\Vert\,R),
\]
where $R$ is the reference restricted to the observation positions. The logarithm of the density ratio of $P_{\rm M}$ to $R$ is a sum of initial and consecutive terms, so its expectations under $P$ and $P_{\rm M}$ coincide. This explains the adjacent structure of the bridge for a given reference.

\paragraph{Sampling a path through the observations.}
In finite-sample training, stage $k$ assigns positive weights $\alpha^k$ summing to one over its observations, omitting any zero-weight indices. From adjacent couplings $\Pi^k$ with marginals $\alpha^k$ and $\alpha^{k+1}$, transition matrices $P^k_{ij}=\Pi^k_{ij}/\alpha_i^k$ define a Markov index law $P_I$ whose stage marginals equal $\alpha^k$ by induction. For an encoder density $q_{k,i}$ on the state at index $i$, we use the following variational path law and reference with independent indices,
\begin{align*}
 P_I(\mathbf i)&=\alpha^0_{i_0}\prod_{k=0}^{K-2}P^k_{i_k i_{k+1}},&
 \cprob(\mathbf i,\mathbf z)&=P_I(\mathbf i)\prod_{k=0}^{K-1}q_{k,i_k}(z_k),\\
 R_{\rm aug}(\mathbf i,\mathbf z)&=\left(\prod_{k=0}^{K-1}\alpha^k_{i_k}\right)p_0(z_0)
 \prod_{k=0}^{K-2}p_{h_k}(z_{k+1}\mid z_k).
\end{align*}
Here $p_0$ denotes the initial density. Conditional on the index path, the encoder draws are independent. This particular choice makes the expected transitions computable from the moments of each encoding. The expected negative log observation likelihood is
\[
 \mathcal D=\sum_{k,i}\alpha^k_i\E_{q_{k,i}}\big[-\log p_\psi(x_{k,i}\mid T_\omega^{-1}(Z_k))\big],
\]
where $p_\psi$ is the decoder likelihood and $Z_k$ denotes the state at $\tau_k$ in this appendix. Expanding the logarithm of the path density ratio gives
\begin{align}
 \lseq &= \mathcal D+\KL(\cprob\,\Vert\,R_{\rm aug})\nonumber\\
 &=\underbrace{\mathcal D-\sum_{k,i}\alpha_i^k\mathcal H(q_{k,i})}_{\mathcal L_{\rm enc}}
 \underbrace{-\sum_i\alpha_i^0\E_{q_{0,i}}\log p_0(Z_0)}_{\mathcal L_{\rm init}}
 +\sum_{k=0}^{K-2}\left[\sum_{ij}\Pi^k_{ij}\mathcal C^k_{ij}
 +\KL(\Pi^k\,\Vert\,\bar\Pi^k)\right],\label{eq:expand}\\
 \mathcal C^k_{ij}&=\E_{q_{k,i}q_{k+1,j}}\big[-\log p_{h_k}(Z_{k+1}\mid Z_k)\big].\nonumber
\end{align}
The differential entropy $\mathcal H$ occurs once per visited state. The index contribution is a sum over pairs because $P^k_{ij}/\alpha_j^{k+1}=\Pi^k_{ij}/\bar\Pi^k_{ij}$. Thus each adjacent plan contributes its expected transition cost and the information it carries relative to independent draws.

\paragraph{Proof of Lemma~\ref{lem:maxent}.}
Write $\bar P_I(\mathbf i)=\prod_{k=0}^{K-1}\alpha^k_{i_k}$ and $D(\mathbf i)=\sum_{k=0}^{K-2}d^k_{i_k i_{k+1}}$. By induction on $k$, $P_I$ has consecutive marginals $\Pi^k$ and stage marginals $\alpha^k$. Sinkhorn scaling in Eq.~\eqref{eq:match} implies $\log(P_I(\mathbf i)/\bar P_I(\mathbf i))=-D(\mathbf i)+\sum_{k=0}^{K-1}f_k(i_k)$ for stage potentials $f_k$. For any joint index law $P$ whose stage marginals equal $\{\alpha^k\}$, expectations of $\sum_k f_k(i_k)$ under $P$ and $P_I$ coincide, and $\KL(P\,\Vert\,\bar P_I)=-H(P)+\sum_{k=0}^{K-1}H(\alpha^k)$. Expanding $\KL(P\,\Vert\,P_I)$ yields
\[
 \big(\E_P[D]+\KL(P\,\Vert\,\bar P_I)\big)-\big(\E_{P_I}[D]+\KL(P_I\,\Vert\,\bar P_I)\big)=\KL(P\,\Vert\,P_I)\ge 0.
\]
Whenever $\E_P[D]\le\E_{P_I}[D]$, rearranging gives $H(P_I)-H(P)=\big(\E_{P_I}[D]-\E_P[D]\big)+\KL(P\,\Vert\,P_I)\ge\KL(P\,\Vert\,P_I)$, so $H(P)$ is uniquely maximized at $P=P_I$. Likewise, for arbitrary given adjacent couplings $\{\Pi^k\}$ with stage marginals $\{\alpha^k\}$, $\log P_I(\mathbf i)=\sum_{k=0}^{K-2}\log\Pi^k_{i_k i_{k+1}}-\sum_{k=1}^{K-2}\log\alpha^k_{i_k}$ depends only on adjacent and single-stage marginals, so every law $P$ sharing $\{\Pi^k\}$ satisfies $H(P_I)-H(P)=\KL(P\,\Vert\,P_I)\ge 0$.

\paragraph{Precomputed features.}
Each additive coupling $(u_1,u_2)\mapsto(u_1,u_2+g_\ell(u_1))$ in Eq.~\eqref{eq:coupling} has a triangular Jacobian with unit diagonal blocks, and each orthogonal mixing matrix has determinant $\pm 1$, so their composition $T_\omega$ contributes zero log-volume change. On precomputed features we evaluate the initial and transition densities at the transformed states, retain the index term, and omit $\mathcal L_{\rm enc}$. Equivalently, adding isotropic Gaussian noise $\epsilon I$ around each transformed state has parameter-independent differential entropy under volume preservation, and taking $\epsilon\downarrow 0$ leaves the quadratic transition costs.

\subsection{Reference Transitions and Soft Correspondences}\label{app:reftrans}

Starting at $z$ and integrating Eq.~\eqref{eq:sde} gives
\[
 Z_{t+h}=e^{hB}z+\int_0^h e^{vB}b\,\mathrm dv+
 \int_t^{t+h} e^{(t+h-u)B}Q^{1/2}\,\mathrm dW_u .
\]
The stochastic integral is a centered Gaussian with covariance $C_h$ in Section~\ref{sec:predict}. The block exponential identities \citep{vanloan1978computing}
\[
 \exp\!\left(h\begin{bmatrix}B&b\\0&0\end{bmatrix}\right)=
 \begin{bmatrix}A_h&a_h\\0&1\end{bmatrix},\qquad
 \exp\!\left(h\begin{bmatrix}B&Q\\0&-B^\top\end{bmatrix}\right)=
 \begin{bmatrix}A_h&U_h\\0&A_h^{-\top}\end{bmatrix},\qquad C_h=U_h A_h^\top
\]
allow direct evaluation. In the second identity, differentiating the product $U_h A_h^\top$ yields $C'_h=BC_h+C_hB^\top+Q$, with $C_0=0$. Evaluating the first block exponential at $-h$ gives the exact inverse mean map $\Phi_{-h}=\Phi_h^{-1}$.

\paragraph{Terms that affect the plan.}
Write $\Sigma_{k,i}$ for the covariance of $q_{k,i}$, which is zero on precomputed features. Given indices $i,j$ and $h=h_k$, the residual $Z_{k+1}-A_h Z_k-a_h$ has covariance $\Sigma_{k+1,j}+A_h\Sigma_{k,i}A_h^\top$ by conditional independence. Expanding each state about its mean gives
\begin{equation}\label{eq:costfull}
 \mathcal C^k_{ij}=d^k_{ij}+\tfrac12\log\det(2\pi C_h)
 +\tfrac12\tr(C_h^{-1} A_h\Sigma_{k,i} A_h^\top)
 +\tfrac12\tr(C_h^{-1}\Sigma_{k+1,j}).
\end{equation}
Because the last three terms are constant across pairs, row-specific, or column-specific, the marginals fix their expectations during matching, while they still enter parameter updates whenever they depend on trainable parameters. Equation~\eqref{eq:costfull} holds under finite second moments of $q_{k,i}$, with task-specific settings given in Appendix~\ref{app:impl}.

\paragraph{Scaling and composition.}
For fixed model parameters the coupling objective in Eq.~\eqref{eq:expand} is strictly convex for each edge. Introducing multipliers for the two marginals and differentiating gives the solution
\[
 K^k_{ij}=\exp(-d^k_{ij}),\qquad
 \Pi^k=\diag(u)K^k\diag(v),\qquad
 u\leftarrow\alpha^k/(K^kv),\quad v\leftarrow\alpha^{k+1}/((K^k)^\top u).
\]
The factors $\alpha_i^k\alpha_j^{k+1}$ are absorbed into $u,v$. Alternating the two divisions elementwise enforces the marginal constraints. Equivalently, the index reference assigns weight proportional to $\prod_k\alpha^k_{i_k}\exp(-\sum_k d^k_{i_k i_{k+1}})$ to each path. Minimizing relative entropy to this reference with the given marginals gives the same plans.

For $r<s$, summing out intermediate indices of $P_I$ gives the multi-span plan $\Pi^{rs}=\diag(\alpha^r)P^r\cdots P^{s-1}$. Although adjacent Sinkhorn problems decouple for a fixed reference, updating shared parameters across stages feeds back into every adjacent cost at the next refresh.

\subsection{Regression across Multiple Spans}\label{app:spanreg}

\paragraph{Whitened residuals.}
Weighting span $(r,s)$ by $V_s^{-1}$ and its reverse residual by $V_r^{-1}$ scales short- and long-span residuals by each destination group's spread. Algorithm~\ref{alg:main} thus alternates $\lseq$ updates for $(\Theta,\{\Pi^k\})$, through which $Q$ shapes the matches, with $V_s^{-1}$-weighted regression for $(B,b)$, rather than updating $(B,b)$ on Eq.~\eqref{eq:lseq} under $C_h^{-1}$ where forward means still contract (Appendix~\ref{app:digitresults}). Let $\bar m_k=\sum_i\alpha_i^k m_{k,i}$ and $V_k=\sum_i\alpha_i^k(m_{k,i}-\bar m_k)(m_{k,i}-\bar m_k)^\top$, using symmetric square roots for $V_k\succ 0$. Setting $h=h_{rs}=\deltars$, define
\[
 X=V_r^{-1/2}(m_{r,i}-\bar m_r),\qquad Y=V_s^{-1/2}(m_{s,j}-\bar m_s),\qquad
 M=V_s^{-1/2}A_h V_r^{1/2},\qquad c=V_s^{-1/2}(\Phi_h(\bar m_r)-\bar m_s).
\]
Applying $\Phi_h$ in these coordinates gives $MX+c$, and $\Phi_{-h}=\Phi_h^{-1}$ gives
\begin{align*}
 \|m_{s,j}-\Phi_h(m_{r,i})\|_{V_s^{-1}}^2&=\|Y-MX-c\|^2,\\
 \|m_{r,i}-\Phi_{-h}(m_{s,j})\|_{V_r^{-1}}^2&=\|X-M^{-1}(Y-c)\|^2.
\end{align*}
Evaluating the reverse term at the observed destination is essential, because feeding it the forward prediction $\Phi_h(m_{r,i})$ would give zero error for any invertible map. While an unconstrained shift could set $c=0$ on a single span, the offset remains active when one generator $(B,b)$ is shared across spans. In practice, adding a small positive diagonal ridge to each covariance stabilizes low-variance directions, and the identities above hold with those same regularized matrices.

\paragraph{Computing the expectation.}
For one span let $F_r,G_s$ have rows $(m_{r,i}^\top,1)$ and $m_{s,j}^\top$ respectively, and $L=[A_h\ a_h]$. Starting from $H_r=F_r^\top\diag(\alpha^r)$, propagate $H_{k+1}=H_kP^k$. The cross moment $H_sG_s=F_r^\top\Pi^{rs}G_s$ requires no dense long-span plan. The uncentered second moment of the residual is
\[
 G_s^\top\diag(\alpha^s)G_s + L F_r^\top\diag(\alpha^r) F_r L^\top
 -L H_sG_s-(L H_sG_s)^\top .
\]
Taking its trace against $V_s^{-1}$ gives the contribution to Eq.~\eqref{eq:dyn}. The moments and intervals stay fixed during each drift update, and the same cross moments give the reverse term under the transposed plan. Each refresh solves $n_k\times n_{k+1}$ adjacent couplings and propagates moments in $O(d\,n_k n_{k+1})$ operations, caching $O(d^2)$ cross moments for subsequent drift steps. When $d$ is large, as in 512-dimensional face features, we instead sample Markov index chains $(i_0,\ldots,i_{K-1})\sim P_I$ via $\{P^k\}$, parameterize $B$ and $Q$ in block-diagonal form, and evaluate Eq.~\eqref{eq:dyn} directly on the sampled pairs $(i_r,i_s)$ without forming $O(d^2)$ moment matrices or dense $\Pi^{rs}$. Dense adjacent matching still requires storage proportional to $n_k n_{k+1}$.

\paragraph{Multi-span residual decomposition.}
Consider three consecutive stages $0,1,2$ under the Markov index law $P_I(i,j,\ell)=\Pi^0_{ij}\Pi^1_{j\ell}/\alpha^1_j$. Because $\Phi_{h_{02}}(z)=A_{h_1}\Phi_{h_0}(z)+a_{h_1}=\Phi_{h_1}(\Phi_{h_0}(z))$, inserting $\Phi_{h_1}(m_{1,j})$ splits the two-stage residual for any intermediate index $j$ as
\[
 m_{2,\ell}-\Phi_{h_{02}}(m_{0,i})
 =\big(m_{2,\ell}-\Phi_{h_1}(m_{1,j})\big)+A_{h_1}\big(m_{1,j}-\Phi_{h_0}(m_{0,i})\big)
 =e^1_{j\ell}+A_{h_1}e^0_{ij}.
\]
Summing $P_I(i,j,\ell)$ over $j$ gives $\Pi^{02}_{i\ell}$, over $\ell$ gives $\Pi^0_{ij}$, and over $i$ gives $\Pi^1_{j\ell}$. Conditional on $j$, indices $i$ and $\ell$ are independent under $P_I$ with conditional expectations $\E[e^0_{ij}\mid j]=m_{1,j}-a^{\rm in}_{1,j}=r^{\rm in}_{1,j}$ and $\E[e^1_{j\ell}\mid j]=a^{\rm out}_{1,j}-\Phi_{h_1}(m_{1,j})=r^{\rm out}_{1,j}$. Expanding $\|A_{h_1}e^0_{ij}+e^1_{j\ell}\|_{V_2^{-1}}^2$ under $P_I$ therefore yields Eq.~\eqref{eq:spandecomp}.

\section{Analysis of the Parameter Updates}\label{app:checks}

\subsection{Coordinate Gradients from Adjacent Transitions}\label{app:coordgrad}

Fix the current plans, intervals and reference process. In Eq.~\eqref{eq:costfull}, the variance traces do not depend on the encoder means, so the terms in $\sum_k\langle\Pi^k,\mathcal C^k\rangle$ involving an intermediate state mean $m_{k,i}$ ($1\le k\le K-2$) reduce to $\mathcal J_{k,i}$ in Eq.~\eqref{eq:coord}. The incoming column of $\Pi^{k-1}$ gives a distribution over its possible predecessors. The outgoing row of $\Pi^k$ gives a distribution over its possible successors. Define the incoming prediction, outgoing target and corresponding residuals by
\[
\begin{aligned}
 a^{\rm in}_{k,i}
 &=\sum_j\frac{\Pi^{k-1}_{ji}}{\alpha_i^k}
         \Phi_{h_{k-1}}(m_{k-1,j}),&
 a^{\rm out}_{k,i}
 &=\sum_\ell\frac{\Pi^k_{i\ell}}{\alpha_i^k}m_{k+1,\ell},\\
 r^{\rm in}_{k,i}&=m_{k,i}-a^{\rm in}_{k,i},&
 r^{\rm out}_{k,i}&=a^{\rm out}_{k,i}-\Phi_{h_k}(m_{k,i}).
\end{aligned}
\]
The incoming quantity averages predictions made from the previous population, and the outgoing quantity averages observed states in the next population, each with weights summing to one by the marginal constraints. Differentiating the two incident quadratic sums in Eq.~\eqref{eq:coord} using $\sum_j\Pi^{k-1}_{ji}=\alpha^k_i$ and $\sum_\ell\Pi^k_{i\ell}=\alpha^k_i$ gives Eq.~\eqref{eq:coordgrad},
\[
\begin{aligned}
 \frac{1}{\alpha_i^k}\nabla_{m_{k,i}}\mathcal J_{k,i}
 &= C_{h_{k-1}}^{-1}\big(m_{k,i}-a^{\rm in}_{k,i}\big)
 - A_{h_k}^{\top} C_{h_k}^{-1}
      \big(a^{\rm out}_{k,i}-\Phi_{h_k}(m_{k,i})\big)
 = C_{h_{k-1}}^{-1}r^{\rm in}_{k,i}-A_{h_k}^{\top} C_{h_k}^{-1}r^{\rm out}_{k,i}.
\end{aligned}
\]
The first term moves the state toward the incoming prediction under gradient descent. In the second term the transpose of $A_{h_k}$ carries the outgoing residual back to the same state. Both terms are then multiplied by the transpose of the Jacobian of the state with respect to the shared parameters. A single update to those parameters can therefore change costs even between two other populations. The first and last observations each contribute only one of the two transition terms.

\paragraph{Gradient with respect to the interval length.}
Holding the states and the other process parameters fixed, the mean and covariance in Eq.~\eqref{eq:transition} obey
\[
 \frac{\partial\Phi_h(z)}{\partial h}=B\Phi_h(z)+b,\qquad
 \frac{\partial C_h}{\partial h}=A_h Q A_h^\top .
\]
For one pair of states $z,z'$, let $e_h=z'-\Phi_h(z)$ and $\dot C_h=\partial C_h/\partial h$. Differentiating the Gaussian negative log density gives
\[
 \frac{\partial[-\log p_h(z'\mid z)]}{\partial h}
 =-\big(B\Phi_h(z)+b\big)^\top C_h^{-1}e_h
 +\tfrac12\tr(C_h^{-1}\dot C_h)
 -\tfrac12 e_h^\top C_h^{-1}\dot C_h C_h^{-1}e_h .
\]
The first term measures how shifting the predicted mean changes the residual, while the last two terms balance the Gaussian log-determinant against the inverse covariance, so the weighted pairs calibrate both travel distance and dispersion over $h$. Averaging over pairs under the current plan updates the interval weights, while normalizing $\sum_{k=0}^{K-2}h_k=1$ in Section~\ref{sec:pair} fixes the overall progression unit when physical timestamps are absent.

\subsection{Proofs of Theorem~\ref{thm:opt} and Corollary~\ref{cor:shared}}\label{app:proofs}

Let $R=\E_{\Pi^{rs}}[YX^\top]$ under the fixed coupling, where $\E[X]=\E[Y]=0$ and $\operatorname{Cov}(X)=\operatorname{Cov}(Y)=I_d$. For unit vectors $p,q$, projections $p^\top Y$ and $q^\top X$ each have unit variance, so Cauchy--Schwarz gives $|p^\top Rq|\le 1$, placing every singular value $\rho_i$ of $R=U\diag(\rho_1,\ldots,\rho_d)W^\top$ in $[0,1]$. Because $\E[(Y-RX)X^\top]=R-RI_d=0$ and $\E[Y-RX]=0$, expanding $(Y-MX-c)=(Y-RX)+(R-M)X-c$ yields the second-moment identity
\[
 \E\!\big[(Y-MX-c)(Y-MX-c)^\top\big]=S+(M-R)(M-R)^\top+cc^\top,\qquad S:=I_d-RR^\top.
\]
Taking the trace establishes Eq.~\eqref{eq:fwdproj}, uniquely minimized at $M=R$ and $c=0$ with forward center covariance $RR^\top$. When $S\succ 0$ and $D\succ 0$, twice the expected negative Gaussian log density equals
\[
 d\log(2\pi)+\log\det D+\tr(D^{-1}S)+\tr\!\big(D^{-1}(M-R)(M-R)^\top\big)+c^\top D^{-1}c.
\]
The last two terms vanish uniquely at $M=R$ and $c=0$, and the remaining excess over $D=S$ equals $2\,\KL(\mathcal N(0,S)\,\Vert\,\mathcal N(0,D))$, proving Theorem~\ref{thm:opt}(i).

For an invertible matrix $M=L\diag(s_1,\ldots,s_d)N^\top$ with $s_i>0$, define the orthogonal polar factor $O=LN^\top$ and correlations $a_i=(L^\top R N)_{ii}\in[-1,1]$. Centering of $X,Y$ separates the shift penalty $J(M,c)-J(M,0)=\|c\|^2+\|M^{-1}c\|^2$. Setting $u_i=s_i+s_i^{-1}\ge 2$ and expanding $J(M,0)$ in the orthonormal bases $L,N$ gives
\begin{align*}
 J(M,0)-J(O,0)&=\sum_{i=1}^d\big[(u_i^2-2a_i u_i)-(4-4a_i)\big]
 =\sum_{i=1}^d(u_i-2)(u_i+2-2a_i)\\
 &\ge\tfrac12\sum_{i=1}^d(u_i-2)(u_i+2)
 =\tfrac12\sum_{i=1}^d(s_i-s_i^{-1})^2
 \ge 2\sum_{i=1}^d(\log s_i)^2,
\end{align*}
using $u_i+2-2a_i\ge u_i\ge(u_i+2)/2$ and $|s-s^{-1}|=2|\sinh(\log s)|\ge 2|\log s|$. Hence every global minimizer of $J(M,c)$ satisfies $c=0$ and $s_i=1$ for all $i$, so $M$ is orthogonal. Conversely, any deterministic affine predictor $\widehat Y=MX+c$ matching $\E[\widehat Y]=0$ and $\operatorname{Cov}(\widehat Y)=I_d$ satisfies $c=0$ and $MM^\top=I_d$. On this orthogonal feasible set, $\|X-M^{-1}Y\|^2=\|MX-Y\|^2$ holds pointwise, so $J(M,0)=2\,\ell^{\mathrm{fwd}}_{rs}(M,0)=4\big(d-\tr(M^\top R)\big)$. Because each diagonal entry of $U^\top MW$ is at most one, $\tr(M^\top R)=\tr(\diag(\rho_i)W^\top M^\top U)\le\sum_{i=1}^d\rho_i$, attained at $M^\star=UW^\top$, uniquely when all $\rho_i>0$, with $J^\star=4(d-\sum_{i=1}^d\rho_i)$ and excess forward risk $\|UW^\top-R\|_F^2=\sum_{i=1}^d(1-\rho_i)^2$, proving Theorem~\ref{thm:opt}(ii). Combining $J(M,c)-J(M,0)=\|c\|^2+\|M^{-1}c\|^2$ and $J(O,0)\ge J^\star$ with the bound above gives
\[
 J(M,c)-J^\star=\big(\|c\|^2+\|M^{-1}c\|^2\big)+\big[J(M,0)-J(O,0)\big]+\big[J(O,0)-J^\star\big]
 \ge\|c\|^2+\|M^{-1}c\|^2+2\sum_{i=1}^d(\log s_i)^2,
\]
which yields Corollary~\ref{cor:shared} and splits excess bidirectional loss into shift error $\|c\|^2+\|M^{-1}c\|^2$, scale error $J(M,0)-J(O,0)$, and orientation error $J(O,0)-J^\star$. Moreover, since $\sum_{i=1}^d\log s_{rs,i}=\log|\det M_{rs}|=h_{rs}\tr B-\tfrac12\log(\det V_s/\det V_r)$, Cauchy--Schwarz implies $\varepsilon_{rs}\ge\frac{2}{d}\big(h_{rs}\tr B-\tfrac12\log(\det V_s/\det V_r)\big)^2$.

\paragraph{Regularized group covariances.}
When whitening uses regularized matrices $\widetilde V_r=V_r+\Lambda_r$ and $\widetilde V_s=V_s+\Lambda_s$ with positive semidefinite ridges $\Lambda_r,\Lambda_s\succeq 0$, the transformed states $X=\widetilde V_r^{-1/2}(m_{r,i}-\bar m_r)$ and $Y=\widetilde V_s^{-1/2}(m_{s,j}-\bar m_s)$ satisfy $\operatorname{Cov}(X)=I_d-D_x$ and $\operatorname{Cov}(Y)=I_d-D_y$ with $D_x=\widetilde V_r^{-1/2}\Lambda_r\widetilde V_r^{-1/2}\succeq 0$ and $D_y=\widetilde V_s^{-1/2}\Lambda_s\widetilde V_s^{-1/2}\succeq 0$. Introducing zero-mean variables $\xi_x,\xi_y$ with covariances $D_x,D_y$ independent of $(X,Y)$ and of each other produces exact unit-covariance states $\widetilde X=X+\xi_x$ and $\widetilde Y=Y+\xi_y$ sharing the cross-covariance $\E[\widetilde Y\widetilde X^\top]=R$. Expanding the bidirectional loss on $(\widetilde X,\widetilde Y)$ adds the independent noise trace $\tr(D_y+MD_xM^\top+D_x+M^{-1}D_yM^{-\top})$ to $J(M,c)$, after which Corollary~\ref{cor:shared} applies directly to the augmented objective. This additive-ridge identity covers our digit, face and sequencing implementations, whereas the microscopy implementation shrinks small-sample frame covariances toward their diagonal before adding a small ridge. Training minimizes the unaugmented regularized residuals, while Table~\ref{tab:cordecomp} evaluates the exact decomposition under unregularized empirical covariances.

\subsection{Edgewise Covariance Decomposition and Transition Sampling}\label{app:var}

On span $(r,s)$ under the Markov chain $P_I$, define backward conditional forecasts $\widehat Y_k=\E[Y\mid I_k]$ for $r\le k\le s$, with $\widehat Y_s=Y$, and step increments $\Delta_k=\widehat Y_{k+1}-\widehat Y_k$. The Markov property gives $\E[\widehat Y_{k+1}\mid I_k]=\widehat Y_k$, so $\E[\Delta_k\Delta_k^\top]=\E[\widehat Y_{k+1}\widehat Y_{k+1}^\top]-\E[\widehat Y_k\widehat Y_k^\top]$ telescopes across edges while $\E[\widehat Y_r X^\top]=R$, yielding
\[
 I_d-RR^\top=\sum_{k=r}^{s-1}\E[\Delta_k\Delta_k^\top]+\E\!\big[(\widehat Y_r-RX)(\widehat Y_r-RX)^\top\big].
\]
Both terms are positive semidefinite, separating multi-step matching uncertainty along $(r,s)$ from the error of approximating the conditional forecast $\widehat Y_r$ linearly in $X$.

For a starting state $Z$ with covariance $V$, sampling $Z'=\Phi_h(Z)+\eta$ with independent $\eta\sim\mathcal N(0,C_h)$ gives zero cross-covariance between $Z$ and $\eta$, so $\operatorname{Cov}(Z')=A_h V A_h^\top+C_h$. Because $A_h V A_h^\top$ comes from the fitted drift across centers while $C_h$ adds conditional transition noise around each center, transition sampling and drift modification act through distinct mechanisms.

For example, take independent centered unit-variance scalars $X,\xi$ and let $Y=X+\xi$. Forward least squares has slope one, giving variance one across predicted centers, and adding independent noise of variance one recovers the target variance of two. Under the arrival-covariance weighting in Eq.~\eqref{eq:dyn}, the bidirectional affine fit has slope $\sqrt{2}$ so its centers already have variance two, and adding the same noise inflates variance to three.

In Table~\ref{tab:scbi}, predictions pass through $T_\omega^{-1}$ before evaluation. For nonlinear $T_\omega^{-1}$, transforming the latent mean gives $T_\omega^{-1}(\Phi_h(z))$, whereas averaging transformed samples estimates $\E[T_\omega^{-1}(\Phi_h(z)+\eta)]$, which can differ even from a single starting state, and reported variance ratios measure the final predictions in the original feature space.

\clearpage
\section{Implementation Details}\label{app:impl}

\begin{table}[htbp]
\caption{Main configurations. All tasks fit a shared drift over the specified spans, weighting residuals by the inverse covariance of the arrival population. Tables~\ref{tab:direction}b, \ref{tab:video}, \ref{tab:scbi}, and \ref{tab:scquery} also vary the direction of fitting.}
\label{tab:impl}
\centering\small\setlength{\tabcolsep}{2pt}
\begin{tabular*}{\linewidth}{@{\extracolsep{\fill}}lllll@{}}
\toprule
Task & Representation & Intervals & Drift fit & Prediction\\
\midrule
Digits & Trainable image encoder & Learned & Bidirectional, all spans & Mean image trajectory\\
Faces & Transformed DiffAE codes & Learned & Bidirectional, all spans & Direct or target-age edit\\
Microscopy & Positions and morphology & 16\,s & Bidirectional, 1--4 steps & Masks and associations\\
Sequencing & Gene features or PCs & Learned & Forward, all spans & Population samples\\
\bottomrule
\end{tabular*}
\end{table}

We solve adjacent matching problems in the log domain, ending temperature continuation at $1$ as in Eq.~\eqref{eq:match}. Digit, face, and sequencing fits use dual warm starts and a $10^{-4}$ relative marginal tolerance, whereas microscopy initializes dual potentials at zero with a $10^{-7}$ absolute tolerance on the augmented marginals. We parameterize $Q$ as $LL^\top$ with lower-triangular Cholesky diagonal $\operatorname{softplus}(\cdot)+10^{-4}$ on digits, faces and gene expression, add $10^{-6}I$ to $Q$ and $C_h$ in microscopy, and add $10^{-5}I$ to $Q$ and $10^{-6}I$ to $C_h$ on principal-component benchmarks.

\subsection{Rotating MNIST}\label{app:digitimpl}

\paragraph{Splits and queries.}
We partition the 60,000 MNIST training images into 47,995 for training, 5,996 for validation and 6,009 held out, assigning exact pixel duplicates together. The five training groups are disjoint across stages, each containing 500 distinct originals per class for 25,000 originals in total. Labels serve only for sampling. We pretrain a convolutional autoencoder on unrotated training images. For each target angle, we rotate the same 2,560 held-out originals and compute Euclidean nearest neighbors in a frozen copy of the pretrained encoder or in the 784 pixel intensities. MSE uses $[0,1]$ intensities. The 20 interpolation queries in Table~\ref{tab:p0calib} pair the five training angles with interval midpoints $-35^\circ,-15^\circ,12.5^\circ,32.5^\circ$, and six extrapolation queries pair $-40^\circ,0^\circ,40^\circ$ with $\pm55^\circ$, linearly extending the learned rate of the nearest outer interval for the extra $15^\circ$.

\paragraph{Five-stage training.}
The 32-dimensional diagonal Gaussian encoder feeds the process directly. We use Gaussian pixel noise with standard deviation $0.10$. Starting from the common initialization, we train for 25,000 Adam steps with learning rates $0.0003$ for the encoder and decoder and $0.001$ for the other parameters, including the separate drift optimizer. We add $10^{-5}I$ to the target covariance. Every 50 updates we recompute the plans over all 5,000 images per stage. Each update draws 128 reconstruction examples per stage and 128 pairs per adjacent interval. All five-stage MM-LD variants in Tables~\ref{tab:digits} and \ref{tab:digitsingle} keep this 50-step refresh schedule throughout all 25,000 updates, while static matching replaces predicted positions by current ones in the cost.

The five pairs in Table~\ref{tab:direction}b start from the same pretrained weights and process parameters. Seeds 20261215 through 20261219 vary the optimization draws. Within a pair, reconstruction and source indices coincide. Target indices follow each model's current plan. Both arms fit the ten forward spans. We add the ten reversed spans with transposed plans in the bidirectional arm and average over the selected spans. All scores use the final checkpoint.

\paragraph{Comparison methods.}
Static OT fits an affine map in fixed features with equal intervals. OT-CFM \citep{tong2024improving} and MMSFM \citep{lee2025mmsfm} operate on frozen 32-dimensional codes from the pretrained autoencoder with method-specific normalization, running three times with evenly spaced stage positions $\{0,1/4,1/2,3/4,1\}$ under stage order alone for 20,000 and 200,000 updates, respectively. MMSFM has 2,694,208 parameters, draws 768 windows per step and reaches $95.05\pm0.64\%$ retrieval at $10^\circ$. The neural ODE jointly trains the autoencoder and velocity field under the population loss of \citet{zhang2024scnode} across three runs of 12,000 updates each.

\subsection{Face Age Progression}\label{app:faceimpl}

\paragraph{Subjects and coordinates.}
Across the seven FFHQ bands 0--6, 7--14, 15--19, 20--29, 30--39, 40--49 and 50+, we exclude 424 images covering the 48 evaluation faces, ArcFace matches at cosine $0.42$ or above and shared album records, leaving 69,576 for whitening, training and reference selection. We use public DiffAE pretrained on unlabeled FFHQ, while SAM uses an FFHQ StyleGAN generator and Cradle2Cane fine-tunes SDXL-Turbo on age- and gender-annotated FFHQ. We also evaluate on 300 aligned CelebA faces with distinct identities.

We whiten the 512 semantic features by ZCA and learn four additive coupling layers of width 256 \citep{dinh2015nice} followed by orthogonal mixing. The drift consists of sixteen 32-dimensional blocks. The ten-component initial Gaussian mixture has block covariance and the diffusion covariance uses two-dimensional blocks. The drift matrix starts at zero and its offset comes from a linear fit to the age-group means.

\paragraph{Fitting.}
Every 100 steps we balance the two annotated gender categories in each group by sampling without replacement. This yields 6,812, 4,368, 2,546, 8,000, 8,000, 8,000 and 6,910 candidates. We take one stored view per image, compute full adjacent plans and sample 128 chains per drift update. Regression adds $10^{-5}I$ per target block. We run Adam for 3,000 steps with gradient norm capped at 10. Rates are $0.001$ for process and intervals, $0.0001$ for coupling layers and $0.0003$ for mixing angles.

The fixed-coordinate control in Table~\ref{tab:face} and Figures~\ref{fig:face} and \ref{fig:direct}--\ref{fig:agesceleba} fixes the four coupling layers to the identity while updating orthogonal mixing and the process under the same settings.

\paragraph{Direct progression.}
For each nonzero signed displacement we propagate the input's transformed features by the affine mean and invert the coordinate map. Across 250 diffusion steps we store the difference between the preceding noised source image and the reverse mean for the original code, start edits from the same terminal noise, and add these stored residuals to the edited reverse means. The supervised direction regresses the ten FFHQ-Aging fine-interval midpoints $1,4.5,8,12,17,24.5,34.5,44.5,59.5,77.5$ on semantic features with ridge penalty 100, rescaled to the group-mean slope norm.

We estimate ages with InsightFace. For missing estimates in the direct protocol we use ridge regression on DINOv2 features \citep{oquab2024dinov2} fitted to training age groups. Identity is the ArcFace cosine to the input. For a common age span, we interpolate mean endpoint identity against mean estimated span over radii $0.25,0.50,0.75,1,1.25$.

\paragraph{Target-age editing.}
For comparison with SAM, CUSP and Cradle2Cane \citep{alaluf2021sam,gomez2022cusp,liu2025cradle2cane}, source ages use the FFHQ fine-interval midpoint or a frozen CelebA estimate. A shared training-set quantile mapping sends source ages and targets $5,10,15,20,30,50,70$ to the progression scale, placing the seven targets at $-0.664,-0.417,-0.300,-0.053,0.197,0.599,1$. For each target we subtract the mapped source position, evolve 128 source-group codes with the direct-progression checkpoint and add their mean DiffAE shift to the input. Span compares 5 and 70, and identity averages all seven.

\subsection{Cell Segmentation and Tracking}\label{app:videoimpl}

\paragraph{Competing masks.}
We use $1280\times800$ CellTrack videos from BioImage Archive S-BIAD2196. For each pixel $u$ the trainable head returns a foreground logit $a(u)$ and a displacement $v(u)$. A candidate with Cellpose center $c_i$ within 20 pixels receives a higher score when the displaced pixel lies near its center. With learned offset $b_f$, multiplier $\gamma>0$, scale $\sigma_f$ and background logit zero, the scores and assignments are
\[
\ell_i(u)=a(u)+b_f-\frac{\|u+\gamma v(u)-c_i\|^2}{2\sigma_f^2},
\qquad w_i(u)=\frac{\exp \ell_i(u)}{1+\sum_{j\ \mathrm{active}}\exp \ell_j(u)} .
\]
Each pixel is assigned to its highest-scoring candidate if that probability reaches $0.5$, and to background otherwise. Soft masks yield 102 descriptors combining 32-channel feature moments with six area, shape, and contrast statistics. We project them onto 16 orthonormal directions, apply six additive coupling layers, and append the two normalized centroid coordinates.

\paragraph{Image likelihood.}
After local background subtraction and contrast normalization, a decoder reconstructs cell contrast within radius $R$ and returns zero outside, while masks may extend beyond this disk. Unlabeled initialization selects $R=6.24$ over $7.50$ pixels when 16\,s nearest-neighbor displacement standard deviation is below $5$ pixels, which holds on both wells. For contrast $y$, prediction $\hat y_i$, noise scale $\sigma_y$, and distance $r_i$ to the center, the energy relative to background is
\[
e_i=\frac{(y-\hat y_i)^2-y^2}{2\sigma_y^2}+\frac{r_i^2-R^2}{R^2},
\]
combined per candidate with pixel assignment entropy and a Gaussian prior on $\log(\mathrm{area}/\pi R^2)$.

\paragraph{Entry and exit.}
Each frame assigns equal mass to observed candidates and reserves the remainder for a boundary state. Along the two image axes, Gaussian probabilities of remaining inside the field determine the boundary exit or entry probability $p$ from the predicted exit or observed entry location. An interior match adds $-\log(1-p)$ to the transition cost, whereas an entry or exit replaces the quadratic residual by a fixed multiple of state dimension $d=18$ plus $-\log p$ and uses frame-average uncertainty terms. We row-normalize plans, drop boundary states, and renormalize composed interior transitions per span, conditioning multi-step weights on remaining in view. Inference applies linear assignment to negative log plan weights with exits.

\paragraph{Training and scoring.}
We take both even and odd starts at stride two. Each update uses four segments of up to nine frames. AdamW updates the image head, representation and diffusion at initial rates $0.00048,0.0006,0.0018$. A separate Adam step at $0.0018$ fits the drift on the same cached means and plans. With state dimension $d=18$, for target frames with $m>d+2$ cells we shrink the covariance toward its diagonal by $d/(m+d)$ and add $10^{-5}I$, using pooled diagonal variances otherwise. Each video takes 16 passes totaling 208 updates across 580,601 trainable parameters from a shared initialization. Forward fitting takes 727 and 751\,s on four A100 GPUs for 01\_A1 and 08\_H4, bidirectional fitting accumulates the same four segments per step on one A100 GPU, and scoring takes 140--240\,s per well. On fixed Cellulus masks, post-hoc calibration rescales each 16\,s affine map to match observed adjacent-frame means and unit whitened singular values across 435 and 436 frame pairs on 08\_H4 and 01\_A1, then fits one shared drift to their matrix logarithms. Frozen-feature controls hold the forward representation, continuous diffusion, and training plans fixed, refit only the drift, and recompute finite-interval covariances and assignments at evaluation.

LapTrack links the detections of the pretrained Cellpose models \citep{fukai2023laptrack,pachitariu2025cellposesam}. Cellulus and Attrackt train on each video without labels \citep{wolf2023cellulus,lalit2025attrackt}. We developed the observation likelihood on ComplexEye well 03\_F2 and fixed all hyperparameters and initialization rules in our released code before fitting 01\_A1 and 08\_H4 from unlabeled frames alone. In evaluation, we pool instances over the full video at $0.5$ IoU, define crowded cells by another annotated centroid within $22.5$ pixels, and report 16\,s link F1 comparing all predicted and annotated links and 64\,s path recall over annotated identities present at five consecutive sampled frames starting on an even frame.

\subsection{Single-Cell Population Prediction}\label{app:scimpl}

\paragraph{Gene expression.}
For donor 13176 in GSE305370, days 2, 3, 7 and 10 supply 6,071, 7,643, 7,195 and 3,558 cells for selecting 1,000 highly variable genes and pretraining. All 8,485 day 4 cells are held out. A three-block width-768 residual autoencoder maps genes to 32 features under a zero-censored Gaussian observation model. We freeze the encoder, decoder and gene-specific noise scales. We fit four additive coupling layers of width 256, orthogonal mixing and a process with a ten-component initial mixture using transformed posterior means. The fixed-coordinate control in Table~\ref{tab:sc} fixes those coupling layers to identity while updating orthogonal mixing and the process, and regression adds $10^{-5}I$ per target block.

At inference we propagate 1,000 fixed day-3 cells in Table~\ref{tab:sc}, and 1,000 fixed day-2 cells across the longer two-interval span in Table~\ref{tab:scquery} and Figure~\ref{fig:scday4}. We sample from the encoder, transform, sample the conditional Gaussian transition and invert. The decoder combines the source residual and fresh gene noise with weights $\rho=\exp(-2|h|)$ and $\sqrt{1-\rho^2}$ for interval $h$. For zero source values the residual comes from the corresponding truncated Gaussian. We censor the final expression at zero.

\paragraph{Principal components.}
For EB \citep{moon2019visualizing,tong2020trajectorynet} and CITE-seq donor 32606, we use the public precomputed 50-PC benchmark matrices of \citet{tong2024improving} and \citet{ying2026beyond}, where donor 32606 comes from the same CD34$^+$ HSPC time-course series archived with donor 13176 under GEO accession GSE305370 \citep{demeo2025active}. EB contains 2,381, 4,163, 3,278, 3,665 and 3,332 cells, holding out each interior stage in turn. CITE-seq contains 7,476, 6,999, 9,511 and 7,254 cells on days 2, 3, 4 and 7, holding out day 4, with whitening and fitting on retained stages only. We fit an eight-component initial mixture and compare fixed whitened features with four learned coupling layers that alternate updated coordinate halves, adding $10^{-4}I$ to target covariances. To predict a held-out stage without timestamps, we draw 2,000 source cells uniformly with replacement from the prior retained stage, sample one transition per draw to the midpoint between the two learned positions bracketing the held-out stage, and invert. Recorded sampling days place day 4 one quarter of the way from day 3 to day 7 on GSE305370 and CITE-seq, whereas our main protocol uses only stage order and queries the midpoint. To test sensitivity to the released CITE-seq projection, we also refit PCA strictly on the 21,729 cells of retained stages (days 2, 3, and 7) from the published normalized $31{,}240\times22{,}050$ expression matrix, projecting the 9,511 day-4 cells without refitting.

\paragraph{Optimization.}
Adam uses rates $0.002$ for intervals, $0.001$ for process parameters including drift and $0.0003$ for coupling layers. GSE305370 uses 25,000 steps with 256 pairs per edge. Full plans refresh every 50 steps through step 1,000, then every 150. The 50-PC datasets use 8,000 steps, 128 pairs per edge and refresh every 25 steps through step 500, then every 50, with drift updates from step 1 every four and two steps.

\paragraph{Distribution metrics.}
The kernel for MMD$^2$ sums five terms $\exp(-\|x-y\|^2/d)$ with $d$ set to the pooled mean squared distance of distinct pairs times $1/4,1/2,1,2,4$, including within-group diagonals. On GSE305370 we average ten 1,000-cell draws per group, scoring 1,000 predictions against all held-out cells for gene-mean squared error and $W_2$ in 50 training PCs. Public-matrix distances use up to 2,000 cells per group, and variance ratio divides predicted by observed variance.

\clearpage
\section{Additional Experimental Results}\label{app:results}

\subsection{Rotating MNIST}\label{app:digitresults}

\paragraph{Relative intervals and controlled ablations.}
We take successive differences of the five learned positions, normalized to a total span of one. The true shares of the $80^\circ$ span are $12.50\%$, $37.50\%$, $31.25\%$ and $18.75\%$. Expressed as percentages, the four learned intervals have means and sample standard deviations $14.92\pm0.06$, $34.76\pm0.06$, $30.24\pm0.06$, $20.08\pm0.09$ across the five bidirectional fits. For the five forward fits they are $14.16\pm0.04$, $34.59\pm0.08$, $30.91\pm0.06$, $20.34\pm0.09$. The second interval is longest in every fit, followed by the third, fourth and first. Table~\ref{tab:digitsingle} reports controlled three-run ablations from a common initialization, where the full model and frozen encoder coincide with the corresponding rows of Table~\ref{tab:digits}.

\begin{table}[htbp]
\caption{Controlled three-run ablations on five-stage unequal rotating MNIST. Entries give means and sample standard deviations, with $80^\circ$ columns averaging both directions. The frozen-encoder $80^\circ$ MSE standard deviation is $2.6\times10^{-6}$.}
\label{tab:digitsingle}
\centering\small\setlength{\tabcolsep}{4pt}
\begin{tabular*}{\linewidth}{@{\extracolsep{\fill}}lrrr@{}}
\toprule
Variant & $80^\circ$ Top-1 (\%)$\uparrow$ & $80^\circ$ MSE$\downarrow$ & $\pm55^\circ$ MSE$\downarrow$\\
\midrule
Full model & $\mathbf{99.79}\pm0.03$ & $\mathbf{0.00735}\pm0.00001$ & $\mathbf{0.00989}\pm0.00004$\\
Static matching & $0.22\pm0.02$ & $0.09381\pm0.00038$ & $0.07685\pm0.00021$\\
Equal intervals & $91.21\pm0.31$ & $0.01290\pm0.00013$ & $0.03553\pm0.00032$\\
Adjacent pairs only & $99.52\pm0.07$ & $0.00948\pm0.00020$ & $0.01158\pm0.00017$\\
Frozen encoder & $98.20\pm0.04$ & $0.01553\pm0.00000$ & $0.01860\pm0.00005$\\
\bottomrule
\end{tabular*}
\end{table}

The reverse test exchanges the endpoints of each forward query in Table~\ref{tab:direction}b. Inverting the forward fit can magnify small variations in the input (Table~\ref{tab:directionsfull}). For forward prediction over $80^\circ$, the smallest paired retrieval gain across the five seeds is 57.93 percentage points. In the three joint runs of Table~\ref{tab:digits}, $10^\circ$ retrieval averages $99.88\pm0.04\%$ and two-way $80^\circ$ retrieval averages $99.79\pm0.03\%$ in features and $99.77\pm0.03\%$ in pixels. Supplying the true unequal angles to external baselines leaves $80^\circ$ retrieval at $0.10\pm0.04\%$ for OT-CFM ($0.1419\pm0.0018$ MSE) and $0.10\pm0.02\%$ for MMSFM ($0.1140\pm0.0005$ MSE), whereas MM-LD reaches $98.20\%$ even with a frozen encoder.

\begin{table}[htbp]
\caption{Direction of fitting and prediction. Entries give means and sample standard deviations over five paired runs. The two retrieval columns use frozen features and pixels, respectively. Variance ratios use direction-specific targets, so a pooled ratio is N/A.}
\label{tab:directionsfull}
\centering\small\setlength{\tabcolsep}{2pt}
\begin{tabular*}{\linewidth}{@{\extracolsep{\fill}}llrrrr@{}}
\toprule
Fit & Query & Features (\%) & Pixels (\%) & Pixel MSE & Variance ratio\\
\midrule
Forward & $10^\circ$ forward & $99.70\pm0.06$ & $99.40\pm0.11$ & $0.00511\pm0.00008$ & $0.8097\pm0.0007$\\
& $10^\circ$ reverse & $99.75\pm0.07$ & $99.31\pm0.11$ & $0.00785\pm0.00018$ & $1.3270\pm0.0015$\\
& $80^\circ$ forward & $40.23\pm1.33$ & $57.86\pm0.47$ & $0.01897\pm0.00006$ & $0.3258\pm0.0008$\\
& $80^\circ$ reverse & $0.05\pm0.02$ & $0.08\pm0.06$ & $0.27999\pm0.01076$ & $111153\pm34059$\\
& $80^\circ$ mean & $20.14\pm0.67$ & $28.97\pm0.25$ & $0.14948\pm0.00535$ & N/A\\
\midrule
Bidirectional & $10^\circ$ forward & $99.84\pm0.04$ & $99.51\pm0.12$ & $0.00433\pm0.00006$ & $1.0024\pm0.0006$\\
& $10^\circ$ reverse & $99.84\pm0.06$ & $99.48\pm0.16$ & $0.00423\pm0.00008$ & $1.0013\pm0.0007$\\
& $80^\circ$ forward & $99.77\pm0.06$ & $99.77\pm0.03$ & $0.00776\pm0.00006$ & $1.0334\pm0.0015$\\
& $80^\circ$ reverse & $99.83\pm0.03$ & $99.79\pm0.04$ & $0.00706\pm0.00003$ & $0.9824\pm0.0016$\\
& $80^\circ$ mean & $99.80\pm0.04$ & $99.78\pm0.03$ & $0.00741\pm0.00004$ & N/A\\
\bottomrule
\end{tabular*}
\end{table}

\paragraph{Holding the correspondences fixed.}
We freeze the encoder and reference process, split each group into five blocks of 1,000, and compose the adjacent plans within each block. For the same endpoint plan, let $R=U\diag(\rho_1,\ldots,\rho_d)W^\top$ be the whitened cross-covariance in Theorem~\ref{thm:opt}. Independent least squares gives $R$ and $R^\top$ in the two directions, whereas Theorem~\ref{thm:opt}(ii) gives $UW^\top$ and $WU^\top$. At the 10,000-step checkpoint, the two fits retrieve $33.26\%$ and $98.30\%$ of the original instances. At 50,000 steps the figures are $31.30\%$ and $96.92\%$. Each average covers both directions and five blocks from one checkpoint.

In a separate end-to-end 25,000-step comparison, two-way retrieval at $80^\circ$ was $20.29\%$ for direct drift updates on Eq.~\eqref{eq:lseq}, $20.82\%$ for forward regression and $99.82\%$ for bidirectional regression. For the first two methods, deterministic predictions from $-40^\circ$ to $+40^\circ$ retained $41.4\%$ and $38.5\%$ of target variance in the frozen evaluation encoder.

\paragraph{Post-hoc covariance rescaling and continuous paths.}
Observed stage means and covariances at the training groups also allow post-hoc rescaling of a forward fit without using unseen test angles. For each forward model in Table~\ref{tab:direction}b, rescaling only the $-40^\circ$ to $+40^\circ$ endpoint map to match the observed endpoint means and unit whitened singular values without updating the encoder or plans raises forward endpoint retrieval from $40.23\%$ to $99.51\%$ (Table~\ref{tab:p0calib}). Because endpoint rescaling specifies only a single map, reconstructing intermediate states via the principal matrix logarithm of that calibrated affine map in homogeneous coordinates drops $-15^\circ$ retrieval to $12.70\%$, compared with $96.96\%$ for the original forward trajectory. Applying the same principal-logarithm construction to the unmodified bidirectional endpoint map keeps $99.77\%$ endpoint retrieval while dropping $-15^\circ$ retrieval from $99.84\%$ to $13.53\%$.

Rescaling each of the four adjacent forward maps $G_k$ in homogeneous coordinates and fitting one shared generator $\sum_k h_k\log G_k/\sum_k h_k^2$ by least squares on their matrix logarithms reaches $99.86\%$ mean retrieval across 20 interpolation queries and $97.38\%$ across six extrapolation queries. Without a separate calibration step, bidirectional training lowers mean pixel MSE on every paired seed from $0.00954$ to $0.00776$ at $80^\circ$, from $0.00596$ to $0.00563$ across interpolation queries, and from $0.01074$ to $0.00996$ across extrapolation queries.

\begin{table}[htbp]
\caption{Post-hoc covariance calibration and continuous-path checks across the five paired runs of Table~\ref{tab:direction}b. Retrieval (\%) uses the frozen feature evaluator.}
\label{tab:p0calib}
\centering\small\setlength{\tabcolsep}{3pt}
\begin{tabular*}{\linewidth}{@{\extracolsep{\fill}}lrrrr@{}}
\toprule
Variant & $-40^\circ\to+40^\circ$ & $-40^\circ\to-15^\circ$ & 20 interp. & 6 extrap. (MSE)\\
\midrule
Forward training & $40.23\pm1.33$ & 96.96 & 70.17 & 50.22 (0.10027)\\
Forward + calibration, principal log & $99.51\pm0.08$ & 12.70 & 43.68 & 32.02 (0.04495)\\
Forward + adjacent calibration, shared drift & $99.13\pm0.14$ & 99.87 & 99.86 & 97.38 (0.01074)\\
Bidirectional training & $99.77\pm0.06$ & 99.84 & 99.86 & 97.64 (0.00996)\\
Bidirectional endpoint principal logarithm & $99.77\pm0.06$ & 13.53 & 43.94 & 33.08 (0.04401)\\
\bottomrule
\end{tabular*}
\end{table}

Table~\ref{tab:cordecomp} evaluates the exact whitened decomposition of Corollary~\ref{cor:shared} in Appendix~\ref{app:checks}, splitting excess bidirectional loss $\varepsilon_{rs}$ into shift error $\|c_{rs}\|^2+\|M_{rs}^{-1}c_{rs}\|^2$, scale error $J(M_{rs},0)-J(O_{rs},0)$ and orientation error $J(O_{rs},0)-J_{rs}^\star$ across $10^\circ$, $40^\circ$ and $80^\circ$ spans ($-40^\circ$ to $-30^\circ$, $0^\circ$ and $+40^\circ$). To evaluate both regression objectives against an identical optimum $J_{rs}^\star$, the top two blocks hold the learned representation, intervals and Sinkhorn plans fixed at each bidirectional checkpoint and refit a shared generator across all ten spans by forward or bidirectional regression. Forward scale error climbs by three orders of magnitude from $10^\circ$ to $80^\circ$ while mean orientation error remains below $3.0$ against $J_{rs}^\star$ values of $44.29$, $62.38$ and $78.38$, whereas bidirectional regression keeps $80^\circ$ scale error at $1.60$ and mean extreme singular values between $0.772$ and $1.301$. The bottom two blocks evaluate the end-to-end 25,000-step checkpoints from Table~\ref{tab:direction}b under each model's own representation and plans. There, forward $80^\circ$ scale error reaches $5.52\times10^7$ with $s_{\min}=0.00014$ while orientation error stays at $1.14$, showing why covariance rescaling recovers endpoint retrieval and why bidirectional training lowers both scale ($0.96$) and orientation ($0.69$) errors.

\begin{table}[htbp]
\caption{Whitened shift, scale and orientation error decomposition of $\varepsilon_{rs}$ in Corollary~\ref{cor:shared} across five seeds. Entries give means, sample standard deviations and mean singular-value bounds $[s_{\min},s_{\max}]$.}
\label{tab:cordecomp}
\centering\small\setlength{\tabcolsep}{2.5pt}
\begin{tabular*}{\linewidth}{@{\extracolsep{\fill}}llrrrr@{}}
\toprule
Setting and fit & Span & Shift error & Scale error & Orient. error & $[s_{\min},s_{\max}]$\\
\midrule
Common states \& plans, forward & $10^\circ$ & $0.74\pm0.04$ & $15.12\pm0.42$ & $1.32\pm0.03$ & $[0.386,1.080]$\\
& $40^\circ$ & $16.97\pm1.47$ & $814.5\pm50.7$ & $2.98\pm0.19$ & $[0.055,0.841]$\\
& $80^\circ$ & $7.29\pm1.82$ & $20678\pm2982$ & $2.81\pm0.24$ & $[0.010,0.734]$\\
Common states \& plans, bidirectional & $10^\circ$ & $0.15\pm0.01$ & $0.84\pm0.04$ & $0.80\pm0.10$ & $[0.818,1.211]$\\
& $40^\circ$ & $0.66\pm0.03$ & $6.45\pm0.29$ & $2.06\pm0.64$ & $[0.607,1.109]$\\
& $80^\circ$ & $0.06\pm0.01$ & $1.60\pm0.14$ & $2.33\pm0.83$ & $[0.772,1.301]$\\
\midrule
Trained checkpoints, forward & $10^\circ$ & $1.00\pm0.28$ & $28.28\pm0.65$ & $0.88\pm0.03$ & $[0.243,1.066]$\\
& $40^\circ$ & $1115\pm330$ & $14412\pm1888$ & $1.39\pm0.04$ & $[0.009,0.836]$\\
& $80^\circ$ & $2.56\times10^5$ & $5.52\times10^7$ & $1.14\pm0.03$ & $[0.0001,0.760]$\\
Trained checkpoints, bidirectional & $10^\circ$ & $0.19\pm0.03$ & $0.74\pm0.01$ & $0.59\pm0.01$ & $[0.813,1.184]$\\
& $40^\circ$ & $0.58\pm0.09$ & $5.64\pm0.06$ & $0.64\pm0.01$ & $[0.624,1.011]$\\
& $80^\circ$ & $0.15\pm0.07$ & $0.96\pm0.03$ & $0.69\pm0.03$ & $[0.830,1.227]$\\
\bottomrule
\end{tabular*}
\end{table}

\paragraph{Sharing a drift across intervals.}
For angles $0^\circ,45^\circ,90^\circ,135^\circ$, each seed fixes 2,000 originals per stage, disjoint across stages. Separate drifts share the encoder, diffusion and stage positions. Their maps compose across stages. We initialize the drift at zero and the intervals at equal lengths. The autoencoder stays fixed for 1,200 of 12,000 steps. We refresh plans every 40 steps through step 1,600 and every 80 thereafter. Adam rates are $0.0003$ for the autoencoder, $0.0015$ for the initial density, diffusion and intervals, and $0.002$ for drift. The target covariance receives $10^{-4}I$. In Table~\ref{tab:direction}a, both separate-drift fits fail on seed 3 at $7.19\%$ and $13.32\%$, whereas an adjacent-span shared drift reaches $97.77\%$ on seed 3 yet $51.25\%$ on seed 1. Fitting a shared drift over all spans resolves both at $98.83\%$ and $99.65\%$ and yields the lowest first-step pixel MSE on all five seeds, cutting the mean from $0.01755\pm0.01542$ to $0.01011\pm0.00070$. At 3,000 updates, first-step retrieval with all spans averages $8.25\%$ for a frozen encoder and $8.26\%$ for joint training, both below adjacent-span fitting ($56.45\%$ and $56.91\%$). At 12,000 updates, all-span fitting lifts worst-run retrieval across the five seeds from $61.78\%$ to $97.71\%$ even with the encoder frozen ($98.29\pm0.39\%$ mean), and joint training further lowers all-span first-step pixel MSE in every run, from $0.01520\pm0.00050$ to $0.01011\pm0.00070$.

\begin{table}[htbp]
\caption{First-interval retrieval (\%) in both directions across group counts and stage sizes under a shared drift over all spans (three runs).}
\label{tab:sharing}
\centering\small
\begin{tabular*}{\linewidth}{@{\extracolsep{\fill}}rrrr@{}}
\toprule
Images per stage & $K=2$ & $K=3$ & $K=4$\\
\midrule
500 & $0.17\pm0.04$ & $1.19\pm0.65$ & $1.74\pm0.18$\\
1,000 & $0.22\pm0.08$ & $8.16\pm1.36$ & $47.72\pm36.56$\\
1,500 & $0.66\pm0.22$ & $72.56\pm36.84$ & $70.10\pm40.74$\\
2,000 & $2.03\pm0.74$ & $77.69\pm30.35$ & $99.40\pm0.40$\\
3,000 & $67.66\pm43.51$ & $99.63\pm0.15$ & $99.80\pm0.08$\\
4,000 & $99.41\pm0.17$ & $99.87\pm0.03$ & $99.90\pm0.02$\\
\bottomrule
\end{tabular*}
\end{table}

In the group-size comparison (Table~\ref{tab:sharing}), we keep the first two groups unchanged within each row and append separate groups. This changes both the total number of images and the initial interval $1/(K-1)$. With 4,000 images per stage, retrieval exceeds $99\%$ even at $K=2$.

\subsection{Face Age Progression}\label{app:faceresults}

\paragraph{Identity at matched age spans.}
Table~\ref{tab:facematch} gives identity scores at a common displacement and at matched mean age spans for the models in Table~\ref{tab:face}. The six-offset average includes faces with valid identities at all six nonzero positions. The supervised direction caps at mean spans of $43.26$ and $40.53$ years at radius $1.25$ and leaves inputs under age $32$ at mean estimated ages $24.3$ and $22.7$ at $-0.75$, mainly altering adult skin texture and thus keeping higher adult ArcFace similarity. As a sensitivity check, we also apply the DINOv2 age regressor to every face. At radius $0.75$, DINOv2 estimates mean spans of $35.59$ and $38.14$ years for fixed and learned coordinates on FFHQ, and $30.71$ and $37.35$ years on CelebA. Interpolating to a matched 35-year span changes fixed versus full ArcFace similarity from $0.5397$ vs.\ $0.5921$ under InsightFace to $0.5662$ vs.\ $0.5509$ under DINOv2 on FFHQ, and from $0.4504$ vs.\ $0.4849$ to $0.4752$ vs.\ $0.4465$ on CelebA, reversing the ordering at 35 years on both datasets.

Across the evaluation sets, for the 5- and 70-year requests shown in Figure~\ref{fig:face}, mean endpoint similarities on FFHQ and CelebA are $0.4252/0.3239$ for SAM, $0.2407/0.2156$ for CUSP, $0.4026/0.3569$ for Cradle2Cane, $0.5971/0.5426$ for fixed coordinates and $0.5603/0.5101$ for the full model. Table~\ref{tab:facemae} reports mean absolute error between requested and estimated ages over all seven targets on the same edited images. Learned coordinates lower estimated age error over fixed coordinates on both datasets under both InsightFace and DINOv2 age estimators, while SAM reaches lower InsightFace age error with lower identity similarity (Table~\ref{tab:face}).

\begin{table}[htbp]
\caption{Direct progression across displacements and matched age spans. At radius $0.75$, Span is the mean estimated age difference in years, ID6 averages similarity at $\pm0.25,\pm0.50,\pm0.75$, and Ends uses only $\pm0.75$. The next four columns give endpoint similarity at matched mean spans. Max denotes the largest measured span. N/A denotes a span beyond the measured range.}
\label{tab:facematch}
\centering\small\setlength{\tabcolsep}{2pt}
\begin{tabular*}{\linewidth}{@{\extracolsep{\fill}}llrrrrrrrr@{}}
\toprule
Data & Method & Span & ID6 & Ends & 30 yr & 35 yr & 40 yr & 45 yr & Max\\
\midrule
FFHQ & Ours (fixed) & 33.19 & 0.7463 & 0.5581 & 0.6099 & 0.5397 & 0.4890 & 0.4383 & 54.71\\
& Supervised direction & 29.94 & 0.8506 & 0.7252 & 0.7242 & 0.6438 & 0.5620 & N/A & 43.26\\
& Ours (full) & 41.35 & 0.7156 & 0.5057 & 0.6600 & 0.5921 & 0.5241 & 0.4695 & 60.99\\
\midrule
CelebA & Ours (fixed) & 29.22 & 0.7070 & 0.5289 & 0.5182 & 0.4504 & 0.3875 & 0.3345 & 46.37\\
& Supervised direction & 27.75 & 0.7860 & 0.6432 & 0.6085 & 0.5316 & 0.4561 & N/A & 40.53\\
& Ours (full) & 39.26 & 0.6220 & 0.4132 & 0.5691 & 0.4849 & 0.4003 & 0.3131 & 51.48\\
\bottomrule
\end{tabular*}
\end{table}

\begin{table}[htbp]
\caption{Target-age editing mean absolute error in years across all seven target ages (336 FFHQ and 2,100 CelebA requests) on the edited images of Table~\ref{tab:face}.}
\label{tab:facemae}
\centering\small
\begin{tabular*}{\linewidth}{@{\extracolsep{\fill}}lrrrr@{}}
\toprule
& \multicolumn{2}{c}{FFHQ (48 faces $\times$ 7)} & \multicolumn{2}{c}{CelebA (300 faces $\times$ 7)}\\
\cmidrule(lr){2-3}\cmidrule(l){4-5}
Method & InsightFace MAE$\downarrow$ & DINOv2 MAE$\downarrow$ & InsightFace MAE$\downarrow$ & DINOv2 MAE$\downarrow$\\
\midrule
SAM & 12.92 & 6.49 & 14.25 & 6.83\\
CUSP & 16.43 & 8.50 & 17.54 & 10.86\\
Cradle2Cane & 16.54 & 8.30 & 16.79 & 8.12\\
Ours (fixed) & 14.02 & 9.95 & 15.58 & 11.26\\
Ours (full) & 13.05 & 9.53 & 14.53 & 10.90\\
\bottomrule
\end{tabular*}
\end{table}

\paragraph{Variation before decoding.}
We evolve 2,048 codes from the youngest training group and compare them with 2,048 codes from the oldest, using the same pools for each fit. In the first three rows of Table~\ref{tab:facevar}, coordinate updates minimize the drift loss $\ldyn$, where group-covariance whitening between rows two and three lifts the semantic variance ratio from $0.4562$ to $0.9901$ and leading-axis variance ratio from $0.0532$ to $0.7994$. In the final row they minimize the sequence objective $\lseq$ as in Algorithm~\ref{alg:main}, reaching a $1.0039$ semantic variance ratio.

\begin{table}[htbp]
\caption{Predicted-to-observed variance ratios. Semantic and Latent use total variance in DiffAE features and transformed coordinates. PC1 uses the leading axis of the target DiffAE features and PC64 averages the first 64 axis-wise ratios.}
\label{tab:facevar}
\centering\small
\begin{tabular*}{\linewidth}{@{\extracolsep{\fill}}lllrrrr@{}}
\toprule
Fit & Residuals & Coordinate update & Semantic & PC1 & PC64 & Latent\\
\midrule
Forward & Whitened & Regression & 0.0204 & 0.0190 & 0.0182 & 0.0215\\
Bidirectional & Unwhitened & Regression & 0.4562 & 0.0532 & 0.2547 & 1.1043\\
Bidirectional & Whitened & Regression & 0.9901 & 0.7994 & 0.8876 & 1.0189\\
\midrule
Bidirectional & Whitened & Sequence & 1.0039 & 0.7755 & 0.9000 & 1.0226\\
\bottomrule
\end{tabular*}
\end{table}

\subsection{Cell Segmentation and Tracking}\label{app:videoresults}

\paragraph{Detection coverage and association checks.}
Wells 01\_A1 and 08\_H4 contain 70,789 and 44,323 annotated instances, with mask F1 moving from $93.55\%$ forward to $93.58\%$ bidirectional on 01\_A1 and from $89.00\%$ to $89.03\%$ on 08\_H4. Bidirectional fitting recovers 63,065 of 70,403 annotated 16\,s links on 01\_A1 and 35,331 of 43,895 on 08\_H4, up from 62,854 and 34,960 under forward fitting. On 08\_H4, bidirectional mask precision and recall are $90.1\%$ and $88.0\%$, vs.\ $87.1\%$ and $93.1\%$ for Cellulus, and joint training outputs 43,275 masks around initial Cellpose centers vs.\ 47,375 from full-frame embedding clustering in Cellulus. Table~\ref{tab:trackcounts}a separates missed detections from link failures across complete 64\,s tracks, where bidirectional fitting cuts link failures among fully detected paths from 368 to 88 ($76.1\%$) on 01\_A1 and from 548 to 196 ($64.2\%$) on 08\_H4, accounting for $93.0\%$ and $95.1\%$ of the net track gains. Fitting our 18-D coordinates, contrast decoder, and shared drift on fixed Cellulus masks takes 36\,min bidirectional and 37\,min forward on 16 CPU threads and isolates tracking from missed centers (Table~\ref{tab:trackcounts}b). On both wells, adjacent-frame moment calibration lowers five-frame link failures over forward fitting under both end-to-end and frozen forward features and plans, and bidirectional fitting lowers them further. Discordant five-frame windows solved only by calibration versus only by bidirectional fitting are 21 vs.\ 182 (43 vs.\ 451 frozen) on 08\_H4 and 28 vs.\ 67 (16 vs.\ 27 frozen) on 01\_A1.

\begin{table}[htbp]
\caption{Complete 64-second track decomposition and fixed-mask tracking controls. (a) Joint segmentation vs.\ Cellulus + Attrackt, partitioning unrecovered five-frame tracks into missed detections and link failures among fully detected paths. (b) Fixed Cellulus masks (17,579 of 21,382 windows detected on 08\_H4 and 26,807 of 34,629 on 01\_A1, with 39,217 and 58,223 recoverable 16\,s links). The last column gives the cross-window median minimum whitened singular value $s_{\min}$ at four steps.}
\label{tab:trackcounts}
\centering\small\setlength{\tabcolsep}{1.8pt}
\begin{tabular*}{\linewidth}{@{\extracolsep{\fill}}llrrrrr@{}}
\toprule
Well & (a) Joint / baseline & Annotated & All detected & All linked & Missed detection & Link failure\\
\midrule
01\_A1 & Cellulus + Attrackt & 34,629 & 26,807 & 26,769 & 7,822 & 38\\
& Ours (forward) & 34,629 & 29,112 & 28,744 & 5,517 & 368\\
& Ours (bidirectional) & 34,629 & 29,133 & 29,045 & 5,496 & 88\\
\midrule
08\_H4 & Cellulus + Attrackt & 21,382 & 17,579 & 16,924 & 3,803 & 655\\
& Ours (forward) & 21,382 & 14,086 & 13,538 & 7,296 & 548\\
& Ours (bidirectional) & 21,382 & 14,104 & 13,908 & 7,278 & 196\\
\bottomrule
\end{tabular*}
\par\vspace{5pt}
\begin{tabular*}{\linewidth}{@{\extracolsep{\fill}}llrrrrr@{}}
\toprule
Well & (b) Fixed Cellulus masks & 16\,s F1 & 16\,s acc. & 64\,s recall & Link failure & 4-step $s_{\min}$\\
\midrule
08\_H4 & Attrackt & 86.5 & 98.57 & 79.15 & 655 & N/A\\
& Ours (forward) & 87.2 & 98.76 & 80.06 & 460 & 0.064\\
& Ours (calibrated) & 87.4 & 99.23 & 80.68 & 328 & 0.510\\
& Ours (bidirectional) & 87.7 & 99.57 & 81.43 & 167 & 0.535\\
& Frozen (forward) & 86.6 & 97.84 & 78.37 & 821 & 0.013\\
& Frozen (calibrated) & 87.0 & 98.53 & 79.49 & 582 & 0.501\\
& Frozen (bidirectional) & 87.7 & 99.58 & 81.40 & 174 & 0.444\\
\midrule
01\_A1 & Attrackt & 84.3 & 99.95 & 77.30 & 38 & N/A\\
& Ours (forward) & 84.7 & 99.67 & 76.81 & 208 & 0.154\\
& Ours (calibrated) & 84.7 & 99.68 & 76.87 & 186 & 0.633\\
& Ours (bidirectional) & 84.6 & 99.79 & 76.99 & 147 & 0.628\\
& Frozen (forward) & 84.6 & 99.41 & 76.29 & 390 & 0.127\\
& Frozen (calibrated) & 84.7 & 99.76 & 76.97 & 153 & 0.631\\
& Frozen (bidirectional) & 84.6 & 99.81 & 77.00 & 142 & 0.544\\
\bottomrule
\end{tabular*}
\end{table}

\paragraph{Common-proposal links and singular-value diagnostics.}
Using the shared initial Cellpose proposal masks on annotated 16-second links detected at both frames, errors among 17,030 links on 01\_A1 decrease from 202 to 40, corresponding to accuracies of $98.81\%$ and $99.77\%$. On 08\_H4, errors among 4,313 links decrease from 154 to 42, giving accuracies of $96.43\%$ and $99.03\%$. In the crowded subset of 08\_H4 the accuracies are $91.24\%$ and $97.58\%$.

In the learned 18-dimensional coordinates of the joint model, the singular values of the 16-second linear mean map $A_h$ span $0.516$--$0.983$ on 01\_A1 and $0.490$--$0.975$ on 08\_H4 under forward fitting, versus $0.990$--$1.008$ and $0.992$--$1.009$ under bidirectional fitting ($0.979$--$0.983$ and $0.955$--$0.963$ versus $1.007$--$1.009$ on the two position coordinates, and $0.475$--$0.964$ versus $0.991$--$1.009$ on fixed Cellulus masks in 08\_H4). Weighting each span on fixed Cellulus masks by interior coupling mass, median minimum whitened singular values across one to four steps fall under forward fitting as $0.368,0.209,0.117,0.064$ on 08\_H4 and $0.504,0.341,0.231,0.154$ on 01\_A1, whereas calibration ($0.568$ to $0.510$ and $0.672$ to $0.633$) and bidirectional fitting ($0.568$ to $0.535$ and $0.670$ to $0.628$) keep multi-step scales stable. On 08\_H4 with frozen features and plans, frozen bidirectional fitting has a slightly lower four-step whitened $s_{\min}$ than frozen calibration ($0.444$ vs.\ $0.501$) yet far fewer link failures ($174$ vs.\ $582$), indicating that multi-span bidirectional fitting improves orientation, shift, and cross-step consistency beyond restoring scale alone.

\subsection{Single-Cell Population Prediction}\label{app:scresults}

\paragraph{Fitting direction and latent transition sampling.}
Table~\ref{tab:scquery} isolates the interaction between drift fitting direction and latent transition sampling on GSE305370 across three paired autoencoder initializations at 25,000 updates, holding encoder and decoder random draws fixed within each readout pair. When predicting day 4 from day 2 at the order midpoint, adding latent transition noise lowers MMD$^2$ and gene mean error on every initialization for the forward fit (while 50-PC $W_2$ moves from $21.61\pm0.48$ to $22.05\pm0.65$), yet raises both on every initialization for the bidirectional fit ($W_2$ from $21.00\pm0.45$ to $29.18\pm1.54$), where disabling latent transition noise reaches slightly lower MMD$^2$ and gene mean error than forward full sampling. From the closer day-3 start, forward readouts with and without latent transition noise are nearly equal.

\begin{table}[!htbp]
\caption{Drift fitting direction and latent transition sampling on GSE305370 day 4 (25,000 updates, three paired runs, sample standard deviations) under identical encoding and observation draws.}
\label{tab:scquery}
\centering\small\setlength{\tabcolsep}{3pt}
\begin{tabular*}{\linewidth}{@{\extracolsep{\fill}}llrrrr@{}}
\toprule
Drift fit & Transition noise & Day 2 MMD$^2$ & Variance ratio & Gene mean error & Day 3 MMD$^2$\\
\midrule
Forward & Off & $0.0804\pm0.0076$ & $0.806\pm0.028$ & $72.25\pm5.27$ & $0.0282\pm0.0013$\\
Forward & On & $0.0324\pm0.0030$ & $1.215\pm0.035$ & $33.45\pm4.09$ & $0.0286\pm0.0012$\\
Bidirectional & Off & $0.0313\pm0.0027$ & $1.153\pm0.021$ & $31.68\pm2.84$ & $0.0332\pm0.0024$\\
Bidirectional & On & $0.1135\pm0.0095$ & $1.551\pm0.071$ & $129.33\pm18.23$ & $0.0542\pm0.0015$\\
\bottomrule
\end{tabular*}
\end{table}

\paragraph{Individual holdouts and prediction rules.}
We average the three EB holdouts within each seed before reporting sample standard deviations across seeds. Under stage order alone, EB MMD$^2$ changes from $0.1716,0.1218,0.0886$ with fixed coordinates to $0.1984,0.0869,0.0953$ with learned coordinates ($0.1273\pm0.0007$ vs.\ $0.1269\pm0.0052$, Table~\ref{tab:scbaselines}) while lowering $W_2$ from $12.20\pm0.02$ to $11.11\pm0.03$ with variance ratios $0.998$ and $0.850$. On CITE-seq, learned coordinates lower $W_2$ from $49.77\pm0.42$ to $41.14\pm0.52$ (variance ratios $1.415$ and $1.260$).

Tables~\ref{tab:sc} and \ref{tab:scbi} share the same learned forward predictions on EB and CITE-seq, paired across the three seeds with bidirectional fits. On EB, switching center predictions from forward to bidirectional lowers holdout MMD$^2$ from $0.6169,0.2966,0.2809$ to $0.4087,0.0918,0.0817$ while lifting variance ratios from $0.400,0.521,0.550$ to $0.648,0.891,1.001$. With transition sampling, forward fitting reaches $0.1984,0.0869,0.0953$ versus $0.1643,0.1187,0.1185$ for bidirectional fitting, consistent with Appendix~\ref{app:var}: bidirectional centers raise overall spread without local noise around each cell, whereas adding transition noise on top of expanded centers over-disperses predictions.

\paragraph{GSE305370.}
From the day-3 start in Table~\ref{tab:sc}, learned coordinates reach MMD$^2$ $0.0286\pm0.0012$ and gene mean error $28.72\pm0.90$, versus $0.0334\pm0.0011$ and $39.65\pm1.45$ when fixing the additive coupling layers to identity. From the day-2 start, disabling the coupling layers gives MMD$^2$ $0.0427\pm0.0004$, gene mean error $53.17\pm1.07$, $W_2$ in principal components $22.63\pm0.15$, and variance ratio $1.115\pm0.025$ over the three paired initializations, compared with $0.0324\pm0.0030$ and $33.45\pm4.09$ with learned coordinates. Gene mean error is the squared Euclidean distance between the two vectors of mean expression over 1,000 genes. In Figure~\ref{fig:scday4}, MMSFM trained from stage order scatters off the manifold from day 2 ($0.1696\pm0.0118$ MMD$^2$, $210.2\pm9.2$ error), and holding encoding and observation draws fixed on the forward fit shows that omitting latent transition noise concentrates predictions near the trunk whereas sampling the latent transition extends them along both branches.

\paragraph{Direct transitions, conditional bridges, and learned intervals.}
While the Sinkhorn plans $\{\Pi^k\}$ match discrete marginals at observed training stages, our main predictions push starting cells forward directly through the fitted reference transition $p_{h_1}(\cdot\mid z)$ without accessing right-hand populations at test time. To compare direct reference predictions with the closed-form mvOU bridge of Eq.~\eqref{eq:mmsb} between retained stages $\tau_k$ and $\tau_{k+1}=\tau_k+h$ at query fraction $f\in(0,1)$ ($h_1=fh$, $h_2=(1-f)h$), conditioning Eq.~\eqref{eq:transition} on an endpoint pair $(z_a,z_b)$ drawn by row-sampling $b\sim P^k_{a,\cdot}$ gives mean $\Phi_{h_1}(z_a)+K\big(z_b-\Phi_h(z_a)\big)$ and covariance $C_{h_1}-KA_{h_2}C_{h_1}$ with $K=C_{h_1}A_{h_2}^\top(A_{h_2}C_{h_1}A_{h_2}^\top+C_{h_2})^{-1}$. Table~\ref{tab:scbridge} evaluates transition centers, direct transition sampling, and conditional bridge sampling on identical checkpoints and source cells. For the 50-PC settings in Table~\ref{tab:scbridge}, we refit the forward models on the same source-cell draws to store full states for all three readouts, and on GSE305370 we evaluate the forward checkpoints with posterior-mean inputs and independent observation noise ($\rho=0$) matching the latent baselines (gene mean error $30.28\pm2.37$, vs.\ $28.72\pm0.90$ under our full encoder-posterior and residual readout in Table~\ref{tab:scbaselines} and $30.26\pm1.93$ for OT-CFM). Across all four settings, direct reference sampling agrees with endpoint-conditioned bridge sampling within $0.0007$--$0.0038$ mean MMD$^2$. Inserting three learned $50\times 50$ orthogonal rotations between the four coupling layers on 50-PC benchmarks gives direct-sampling MMD$^2$ of $0.1267\pm0.0057$ on EB ($W_1$ $10.84\pm0.04$), $0.1019\pm0.0062$ on public CITE-seq ($W_1$ $39.17\pm0.49$, bridge $38.72\pm0.31$), and $0.1010\pm0.0110$ on retained-stage CITE-seq ($W_1$ $39.60\pm1.03$).

\begin{table}[htbp]
\caption{Same-checkpoint comparison of deterministic transition centers, direct reference transition sampling, and endpoint-conditioned mvOU bridge sampling from the prior retained stage under stage order alone (three runs, means and sample standard deviations). GSE305370 uses posterior-mean inputs and independent Tobit draws ($\rho=0$).}
\label{tab:scbridge}
\centering\small\setlength{\tabcolsep}{2.2pt}
\begin{tabular*}{\linewidth}{@{\extracolsep{\fill}}lrrrrrrrr@{}}
\toprule
& \multicolumn{2}{c}{GSE305370} & \multicolumn{2}{c}{EB (3 holdouts)} & \multicolumn{2}{c}{CITE-seq (public)} & \multicolumn{2}{c}{CITE-seq (retained PCA)}\\
\cmidrule(lr){2-3}\cmidrule(lr){4-5}\cmidrule(lr){6-7}\cmidrule(l){8-9}
Readout & MMD$^2$ & Ratio & MMD$^2$ & Ratio & MMD$^2$ & Ratio & MMD$^2$ & Ratio\\
\midrule
Transition centers & $0.0335\pm0.0019$ & 0.951 & $0.3993\pm0.0150$ & 0.492 & $0.1425\pm0.0103$ & 0.954 & $0.1174\pm0.0070$ & 1.021\\
Direct transition & $0.0294\pm0.0022$ & 1.148 & $0.1264\pm0.0024$ & 0.853 & $0.1065\pm0.0027$ & 1.261 & $0.1082\pm0.0059$ & 1.341\\
Conditional bridge & $0.0286\pm0.0013$ & 1.151 & $0.1294\pm0.0021$ & 0.864 & $0.1103\pm0.0060$ & 1.261 & $0.1089\pm0.0030$ & 1.352\\
\bottomrule
\end{tabular*}
\end{table}

On observed single-cell stages, learned interval shares reflect progression under the fitted time-homogeneous dynamics rather than calendar duration. Expressed as percentages of total observed span, the three intervals on GSE305370 average $26.50\pm0.86$, $36.34\pm0.78$, and $37.16\pm1.63$ under forward fitting ($33.47\pm0.14$, $35.42\pm0.17$, and $31.11\pm0.29$ bidirectional) against calendar shares $12.50,50.00,37.50$. On CITE-seq, the two intervals average $43.53\pm0.32$ and $56.47\pm0.32$ forward ($46.76\pm0.11$ and $53.24\pm0.11$ bidirectional) against calendar shares $20.00$ and $80.00$. Holding out the second, third, or fourth of the five EB groups yields forward interval shares of $28.57/30.78/40.65$, $25.26/35.26/39.48$, and $27.28/33.17/39.54$, placing the final span longest in every forward and bidirectional run.

\begin{table}[!b]
\caption{Predictions from the prior retained stage under stage order alone across three runs (means and sample standard deviations). Error is squared distance between mean expression vectors over 1,000 genes. EB and CITE-seq distances use the 50 principal components of the public benchmarks.}
\label{tab:scbaselines}
\centering\small\setlength{\tabcolsep}{1.6pt}
\begin{tabular*}{\linewidth}{@{\extracolsep{\fill}}lrrrrrr@{}}
\toprule
& \multicolumn{2}{c}{GSE305370} & \multicolumn{2}{c}{EB} & \multicolumn{2}{c}{CITE-seq}\\
\cmidrule(lr){2-3}\cmidrule(lr){4-5}\cmidrule(lr){6-7}
Method & MMD$^2$ & Error & MMD$^2$ & $W_1$ & MMD$^2$ & $W_1$\\
\midrule
OT-CFM & $\mathbf{0.0270}\pm0.0016$ & $30.3\pm1.9$ & $0.1922\pm0.0034$ & $10.72\pm0.02$ & $0.1146\pm0.0096$ & $39.23\pm0.63$\\
SF$^2$M & $0.0275\pm0.0013$ & $30.6\pm1.4$ & $0.1935\pm0.0017$ & $10.70\pm0.03$ & $0.1115\pm0.0084$ & $\mathbf{38.93}\pm0.60$\\
MIOFlow & $0.0427\pm0.0028$ & $48.8\pm3.5$ & $0.1480\pm0.0008$ & $11.22\pm0.03$ & $0.1241\pm0.0052$ & $42.05\pm0.55$\\
APPEX & $0.0384\pm0.0010$ & $43.0\pm1.1$ & $0.1610\pm0.0023$ & $11.41\pm0.03$ & $0.1382\pm0.0030$ & $44.81\pm0.17$\\
mvOU-OTFM & $0.0279\pm0.0019$ & $30.3\pm2.7$ & $0.1572\pm0.0035$ & $\mathbf{10.69}\pm0.03$ & $0.1487\pm0.0100$ & $42.48\pm0.76$\\
MMSFM & $0.0428\pm0.0006$ & $56.0\pm0.7$ & $0.1471\pm0.0246$ & $11.08\pm0.11$ & $0.1249\pm0.0050$ & $40.54\pm0.67$\\
\midrule
Ours (fixed) & $0.0334\pm0.0011$ & $39.7\pm1.5$ & $0.1273\pm0.0007$ & $12.02\pm0.01$ & $0.1806\pm0.0033$ & $48.53\pm0.38$\\
Ours (learned) & $0.0286\pm0.0012$ & $\mathbf{28.7}\pm0.9$ & $\mathbf{0.1269}\pm0.0052$ & $10.87\pm0.01$ & $\mathbf{0.1054}\pm0.0120$ & $39.75\pm0.58$\\
\bottomrule
\end{tabular*}
\end{table}

\paragraph{Comparison methods under stage order and recorded days.}
All methods in Tables~\ref{tab:sc} and \ref{tab:scbaselines} propagate 1,000 fixed day-3 cells on GSE305370 and 2,000 cells drawn from the prior retained stage on 50-PC benchmarks. OT-CFM \citep{tong2024improving}, SF$^2$M \citep{tong2024simulation}, MIOFlow \citep{huguet2022manifold}, APPEX \citep{guan2026appex}, and mvOU-OTFM \citep{zhang2025mvou} pair one-to-one with our three pretrained expression autoencoders on GSE305370, while MMSFM \citep{lee2025mmsfm} runs directly in gene space with nonnegative outputs across three runs (and uses its ODE variant on 50-PC benchmarks). Integrating MIOFlow instead from the first retained stage gives MMD$^2$ of $0.0338\pm0.0029$ on GSE305370, $0.1575\pm0.0045$ on EB, and $0.1178\pm0.0025$ on public CITE-seq ($0.1119\pm0.0024$ on retained-stage PCA). From day 2 on GSE305370 under stage order, MMD$^2$ is $0.0297\pm0.0006$ for SF$^2$M, $0.0306\pm0.0003$ for OT-CFM, $0.0298\pm0.0055$ for mvOU-OTFM, $0.0640\pm0.0030$ for APPEX, and $0.1696\pm0.0118$ for MMSFM. External baselines place the $K_{\mathrm{obs}}$ retained stages at uniform positions $k/(K_{\mathrm{obs}}-1)$ and query the midpoint between neighboring stages. On GSE305370, OT-CFM and SF$^2$M train width-512 velocity and score networks with bridge noise $0.15$ on stagewise optimal-transport pairs for 15,000 updates, MIOFlow trains a width-256 neural ODE against stagewise MMD with energy weight $0.01$ for 4,000 updates, and APPEX alternates 12 closed-form linear SDE and Sinkhorn updates. On 50-PC benchmarks, OT-CFM and SF$^2$M use width 256 for 6,000 updates, MIOFlow runs for 2,500 updates, and APPEX runs 10 rounds. Adapting mvOU-OTFM without velocity labels, we apply isotropic training-set RMS normalization and run five outer reference-update rounds of three-layer width-64 flow and score networks with diffusion noise amplitude $0.1$ (diffusivity $0.005$) and AdamW rate $0.01$ on edge-duration rescaled linear bridges, using 3,000 updates of 256 pairs per edge per round on GSE305370 and 1,600 updates of 128 pairs per edge per round on 50-PC benchmarks before adaptive-ODE readout.

Table~\ref{tab:scdays} reports held-out MMD$^2$ when fixing the supplied time grids during training and querying (day 4 at one quarter of the day-3-to-day-7 span on GSE305370 and CITE-seq, and the five-stage grid on EB). Across all three runs of every benchmark, learning relative intervals from stage order (Table~\ref{tab:scbridge}) yields lower MMD$^2$ than fixing the supplied grids, including on retained-stage CITE-seq PCA ($0.1082\pm0.0059$ vs.\ $0.1518\pm0.0050$, with mvOU-OTFM at $0.2546\pm0.0075$ under fixed days). From day 2 on GSE305370 under recorded days, MM-LD also reaches $0.0324\pm0.0044$ against $0.0344\pm0.0046$ for OT-CFM, $0.0345\pm0.0049$ for SF$^2$M, and $0.0364\pm0.0055$ for mvOU-OTFM. Under stage order on retained-stage CITE-seq PCA (fitted strictly on days 2, 3, and 7), day-3 MMD$^2$ is $0.0922\pm0.0026$ for SF$^2$M ($W_1$ $38.50\pm0.39$), $0.0944\pm0.0045$ for OT-CFM ($38.66\pm0.57$), $0.1009\pm0.0006$ for MM-LD ($39.64\pm0.40$), $0.1284\pm0.0061$ for APPEX ($44.67\pm0.44$), $0.1323\pm0.0032$ for MIOFlow ($43.34\pm0.49$), and $0.1445\pm0.0033$ for mvOU-OTFM ($42.53\pm0.39$).

\begin{table}[!htbp]
\caption{Held-out MMD$^2$ from the prior retained stage when fixing supplied time grids during training and querying (three runs, means and sample standard deviations). GSE305370 uses posterior-mean inputs and independent Tobit draws ($\rho=0$) across latent methods.}
\label{tab:scdays}
\centering\small\setlength{\tabcolsep}{4pt}
\begin{tabular*}{\linewidth}{@{\extracolsep{\fill}}lrrr@{}}
\toprule
Method & GSE305370 (days) & EB (5-stage grid) & CITE-seq (days)\\
\midrule
OT-CFM & $0.0372\pm0.0028$ & $0.1865\pm0.0066$ & $0.1242\pm0.0032$\\
SF$^2$M & $0.0375\pm0.0036$ & $0.1864\pm0.0070$ & $\mathbf{0.1236}\pm0.0031$\\
MIOFlow & $0.0488\pm0.0033$ & $0.1576\pm0.0021$ & $0.1342\pm0.0032$\\
APPEX & $0.0460\pm0.0021$ & $0.1520\pm0.0021$ & $0.1464\pm0.0027$\\
mvOU-OTFM & $0.0389\pm0.0032$ & $0.1792\pm0.0112$ & $0.2636\pm0.0202$\\
MMSFM & $0.0506\pm0.0008$ & $0.1617\pm0.0387$ & $0.1569\pm0.0087$\\
\midrule
Ours (learned) & $\mathbf{0.0350}\pm0.0035$ & $\mathbf{0.1350}\pm0.0026$ & $0.1538\pm0.0099$\\
\bottomrule
\end{tabular*}
\end{table}

\clearpage
\section{Additional Qualitative Results}\label{app:visual}
\subsection{Rotating MNIST}
\begin{center}
\includegraphics[width=\linewidth]{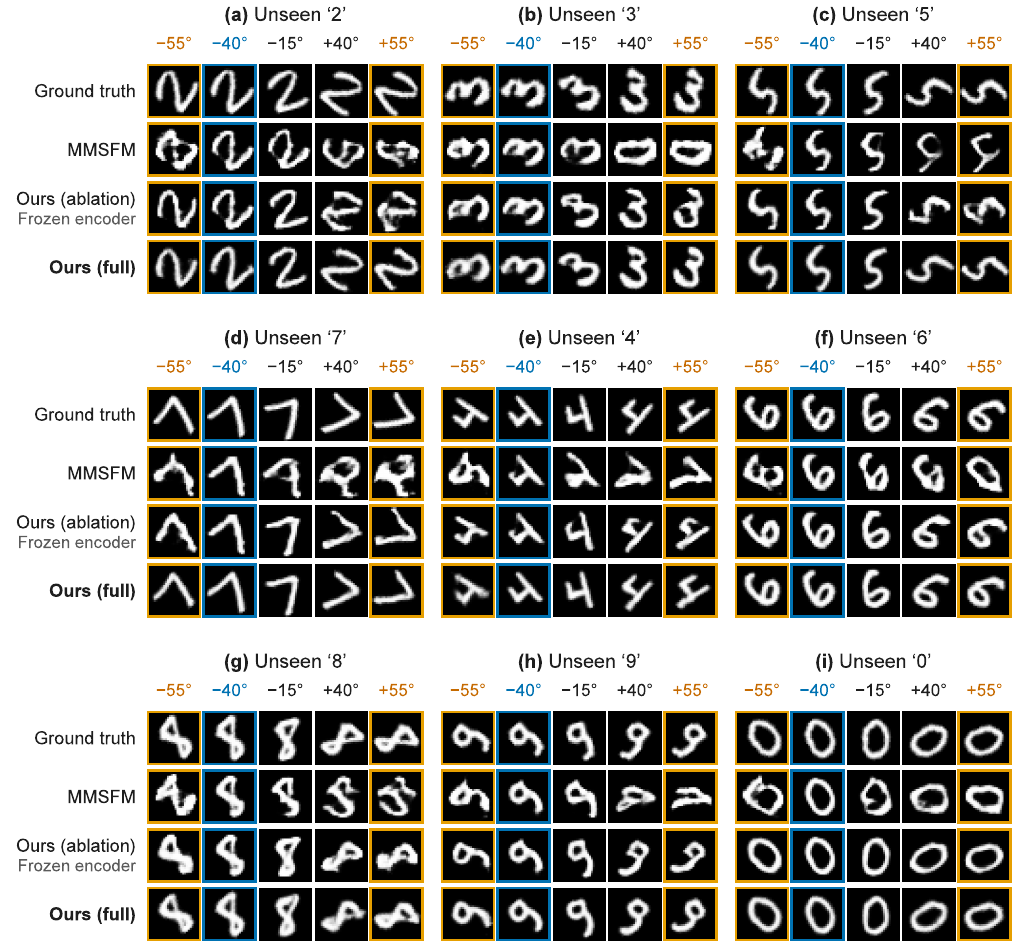}
\captionof{figure}{\textbf{Rotations of nine held-out MNIST images.}
Each group follows the angle order in Figure~\ref{fig:examples}. The blue column marks the source angle $-40^\circ$. The next two columns show interpolation at $-15^\circ$ and an $80^\circ$ rotation to $+40^\circ$. The orange columns show extrapolation to $\pm55^\circ$.
The top row shows the true rotations and the last two rows compare a frozen encoder with joint training.}
\label{fig:rotations}
\end{center}

\clearpage
\subsection{Direct Face Progression}
\begingroup
\noindent\includegraphics[width=\linewidth]{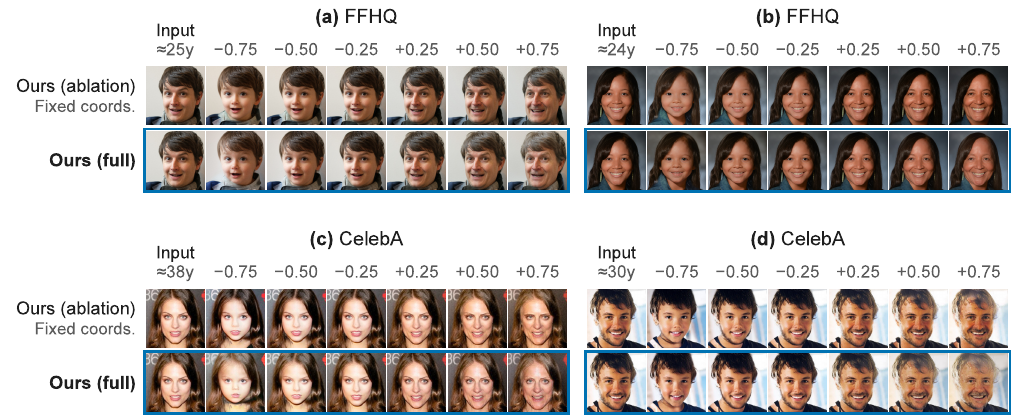}\par
\captionof{figure}{\textbf{Direct progression at six displacements.}
Panels (a)--(c) use the faces in Figure~\ref{fig:face}. Panel (d) adds a second CelebA face.
We apply each displacement directly to the input code without source ages or reference faces.
Tables~\ref{tab:face} and \ref{tab:facematch} compare identity similarity at matched age spans.}
\label{fig:direct}
\endgroup

\subsection{Additional Target-Age Edits}
\begingroup
\newcommand{\agegap}{\vspace{21pt}}
\noindent\includegraphics[page=1,width=\linewidth]{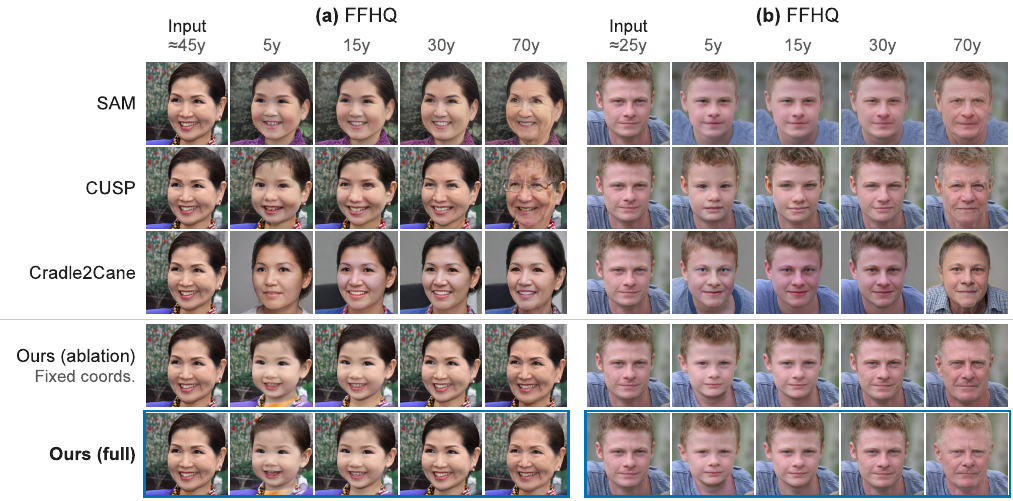}\par
\captionof{figure}{\textbf{Target-age editing on six held-out FFHQ faces.}
The input labels in (a)--(f) give rounded age-group midpoints. The next four columns show the target ages. Both variants of our method apply the mean shift of 128 reference codes from the input's age group.}
\label{fig:agesffhq}

\clearpage
\noindent\includegraphics[page=2,width=\linewidth]{figures/ages_ffhq.pdf}\par\agegap
\noindent\includegraphics[page=3,width=\linewidth]{figures/ages_ffhq.pdf}\par
\captionof*{figure}{\textit{Figure}~\ref{fig:agesffhq} (continued). \textbf{Target-age editing on FFHQ.} Panels (c)--(f) show the remaining four faces. The last two rows of each comparison use fixed and learned coordinates, respectively.}

\clearpage
\noindent\includegraphics[page=1,width=\linewidth]{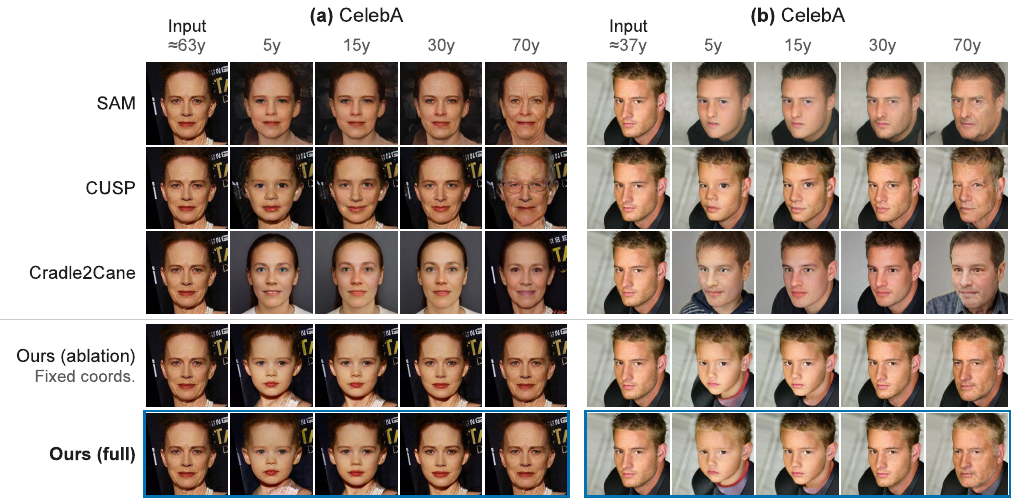}\par\agegap
\noindent\includegraphics[page=2,width=\linewidth]{figures/ages_celeba.pdf}\par
\captionof{figure}{\textbf{Target-age editing on four additional CelebA faces.}
Input ages in (a)--(d) are estimates. We apply the dynamics learned on FFHQ without refitting on CelebA. The figure shows four of the seven target ages evaluated in Table~\ref{tab:face}. Panel (d) uses the same input as Figure~\ref{fig:direct}(d).}
\label{fig:agesceleba}
\endgroup

\clearpage
\subsection{Cell Segmentation and Tracking}
\begingroup\centering
\makebox[\linewidth][c]{\vbox{\offinterlineskip
\hbox{\includegraphics[width=.76\linewidth,viewport=0 192 390 206,clip]{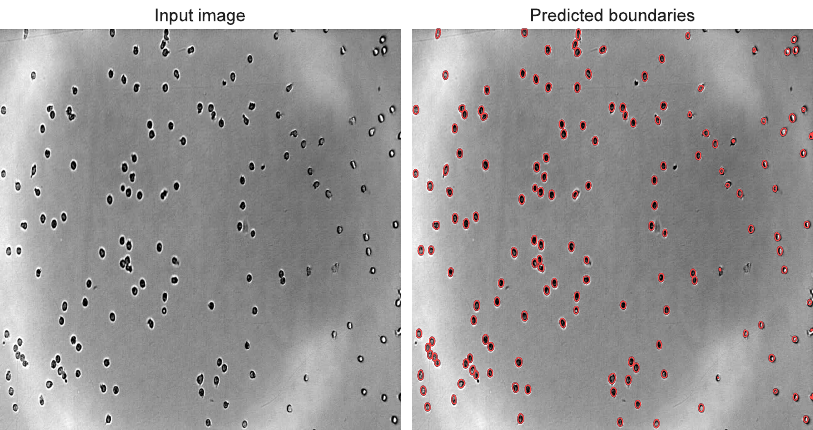}}%
\hbox{\includegraphics[width=.76\linewidth,height=.234\linewidth,viewport=0 0 390 192,clip]{figures/field.pdf}}%
}}\par
\smallskip
\includegraphics[width=.84\linewidth]{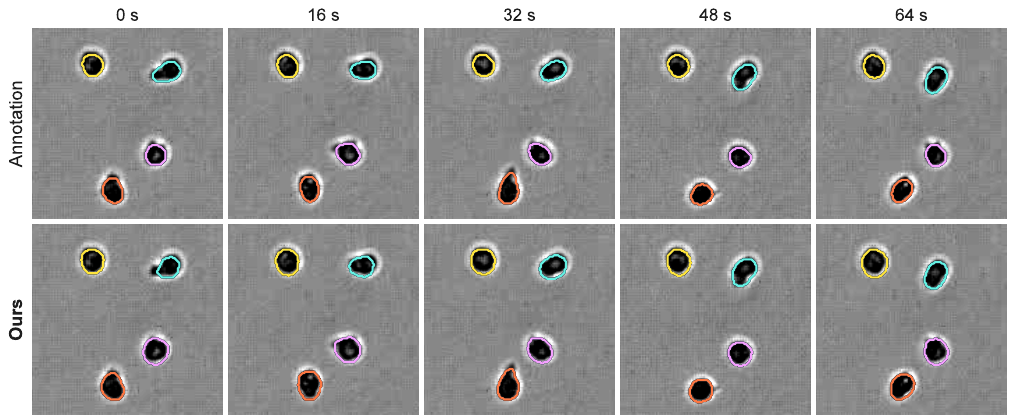}\par
\captionof{figure}{\textbf{Microscopy in well 01\_A1.}
The top row shows the full field at frame 150. Below, four predicted tracks are shown across frames 120, 122, 124, 126, and 128, with colors propagated from frame 120 along predicted links and matching the annotations at all five observations. Table~\ref{tab:video} reports recall over the entire video.}
\label{fig:tracks}
\endgroup

\medskip
\subsection{Single-Cell Population Prediction}
\begingroup\centering
\includegraphics[width=.76\linewidth]{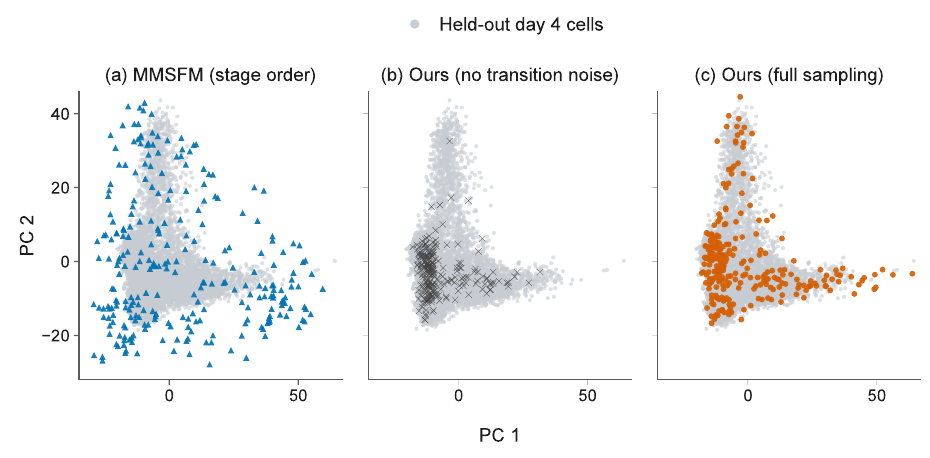}\par
\captionof{figure}{\textbf{Held-out day 4 population prediction on GSE305370.}
Projections onto the first two training principal components show held-out day 4 cells in grey. Propagating from day 2 under stage order, MMSFM scatters off the manifold. Both MM-LD panels use the same forward fit and the same encoding and observation draws. Sampling the latent transition extends predictions farther along both branches of the held-out population.}
\label{fig:scday4}
\endgroup

\end{document}